\documentclass[11pt,letterpaper]{article}
\usepackage[margin=0.87in]{geometry}
\usepackage[T1]{fontenc}
\usepackage{lmodern,microtype}
\usepackage{amsmath,amssymb,booktabs,array,graphicx,xcolor}
\usepackage{titlesec}
\titlespacing*{\section}{0pt}{13pt plus 2pt minus 2pt}{7pt}
\titlespacing*{\subsection}{0pt}{10pt plus 2pt minus 1pt}{4pt}
\titlespacing*{\subsubsection}{0pt}{8pt plus 1pt minus 1pt}{3pt}
\titlespacing*{\paragraph}{0pt}{6pt plus 1pt}{0.65em}
\usepackage[numbers,sort&compress]{natbib}
\usepackage[hidelinks]{hyperref}
\usepackage{caption}
\newcommand{\paperauthors}{Yihao Fang and Boxing Chen}
\newcommand{\rms}{\operatorname{RMS}}
\newcommand{\code}[1]{\texttt{\detokenize{#1}}}
\hypersetup{pdfauthor={\paperauthors},pdftitle={Beyond Recursion Depth: Understanding and Learning Update Strength in Token-Routed Recursive Transformers},bookmarksnumbered=true}
\newcommand{\papertitle}{Beyond Recursion Depth: Understanding and Learning\\[3pt]Update Strength in Token-Routed Recursive Transformers}
\title{\papertitle}
\newcommand{\affiliation}{Huawei Technologies Canada Co., Ltd.}
\author{\paperauthors\\[2pt]\normalsize\affiliation}
\date{}
\begin{document}
\nocite{*}
\begingroup
\centering
{\LARGE\bfseries \papertitle\par}
\vspace{7pt}
{\large\paperauthors\par}
\vspace{2pt}
\affiliation\par
\endgroup
\begingroup
\renewcommand{\thefootnote}{}
\footnotetext[0]{Correspondence to Yihao Fang
  (\href{mailto:yihao.fang@gmail.com}{\nolinkurl{yihao.fang@gmail.com}}) and Boxing Chen
  (\href{mailto:boxing.chen@huawei.com}{\nolinkurl{boxing.chen@huawei.com}}).}
\endgroup
\begingroup
\linespread{0.92}\selectfont
\begin{abstract}
Token-routed recursive Transformers vary how often each token traverses shared layers. How much should each additional pass change the token's representation? We study this question in token-choice Mixture-of-Recursions (MoR), where repeated layers apply their full updates. Load balancing can favor deeper routes even when extra passes disrupt features that support accurate next-token predictions. To mitigate representation shift and ease potential competition between the two objectives, we propose two ReZero-style residual gates that decouple update magnitude from recursion depth. Both preserve the first pass and initialize later passes to the identity. Layer-and-recursion-specific ReZero learns one scalar per layer and additional pass. Recursion-specific ReZero shares one scalar across layers on each additional pass. After 1.07 billion tokens, both achieve lower FineWeb negative log-likelihood (NLL) than Token-choice MoR, uniform scaling and normalized power-law scaling at maximum depths of three, four and six. Both yield smaller median relative updates on every extra pass and smaller pooled input--output angles in nine of ten comparisons. After 29.70 billion tokens at depth three, the two variants achieve NLLs of 2.8679 and 2.8615 and mean zero-shot accuracies of 41.0\% and 41.2\%, respectively, compared with the published Token-choice MoR results of 2.9163 and 40.0\%.
\end{abstract}

\section{Introduction}
\label{sec:intro}
Token-routed recursive Transformers dynamically allocate computation by varying the number of times each token traverses a shared sequence of Transformer layers. While routing determines how many recursive passes a token receives, how strongly each additional pass should update its representation remains an open question. We investigate this question in the token-choice variant of Mixture-of-Recursions (MoR) \citep{bae2025mor}, where a router selects each token's recursion depth in advance. The original formulation applies each layer's full proposed update on every pass. Yet a token might need substantial refinement on its second pass and only a small correction on its third.

Once the second pass has formed a useful feature, the third can refine or disrupt it. Even at initialization, successive updates from a shared layer can reinforce one another \citep{loopmup}. When looped Transformers run beyond their training depth, later passes can turn correct predictions into errors \citep{zhouretention,rld}. To study representation shift within MoR's trained depth range, we measure local update magnitudes and the angle between pooled input and output states.

A token may reach the third pass even when its representation needs little refinement. The balancing loss in Token-choice MoR encourages an even distribution of tokens across exits \citep[Sec.~4.2]{bae2025mor}. In mixture-of-experts language models, a strong balancing penalty can interfere with the language modeling objective \citep{wangbalance}. In MoR, a similar tension could arise if moving tokens to a deeper exit improves balance but disrupts features useful for prediction. Routing shapes which tokens contribute to each layer's gradient, and learning in turn changes the features that guide future routing.

To limit excessive representation shift and ease this potential conflict between prediction and load balancing, we \emph{decouple update magnitude from recursion depth}. The router chooses how many passes a token takes. A learned gate controls how much of each repeated layer's proposed update to apply.

Inspired by ReZero \citep{rezero}, we leave the first pass unchanged and initialize all gates at zero. \emph{Layer-and-recursion-specific ReZero} learns a signed scalar per layer and extra pass. \emph{Recursion-specific ReZero} shares one signed scalar across layers on each extra pass.

We define two fixed baselines (Appendix~\ref{app:fixed_recursive_scaling}). Uniform scaling parallels the inverse loop-count factor in Loop-\(\mu\)P \citep{loopmup}. Normalized power-law scaling reduces the coefficient with each extra pass, much as LayerNorm Scaling \citep{lnscaling} does with layer depth.

After 1.07 billion tokens, both gates yield lower NLL than Token-choice MoR and both fixed baselines at \(K=3,4,6\). On pass three at \(K=3\), the median update relative to the layer input is 3.17\% for Token-choice MoR, 0.40\% for Layer-and-recursion-specific ReZero and 0.08\% for Recursion-specific ReZero. Smaller pooled input--output angles also indicate less local representation shift (Table~\ref{tab:passes} in Appendix~\ref{app:early_passes}). After 29.70 billion tokens at \(K=3\), the two variants exceed the published Token-choice MoR mean zero-shot accuracy by 1.0 and 1.2 percentage points, respectively.

\par\endgroup
\section{Related work}
\label{sec:related}
\subsection{Recursive Transformers and parameter sharing}
Universal Transformers reuse a transformation across depth and allow computation to vary by position \citep{universal}. Relaxed Recursive Transformers specialize shared layers with loop-specific low-rank adaptations \citep{relaxed}. LoopFormer conditions each loop on time and step size \citep{loopformer}, while ARLoop combines earlier states through attention \citep{arloop}. In Middle-Cycle sharing, a layer processes the outputs of earlier layers on its first visit and representations that have already traversed the shared sequence on subsequent visits. We ask how much control a scalar can provide across these different inputs.

\subsection{Adaptive computation and token routing}
Mixture-of-Depths limits the number of tokens processed by each layer \citep{mod}. Token-choice MoR selects how many passes each token takes through a shared sequence of layers \citep{bae2025mor}. The authors report that balancing exits can take a substantial part of early training. We retain their token-choice router, Middle-Cycle weight sharing and recursion-wise caching. We study whether similar exit distributions can coexist with different amounts of representation change.

\subsection{Representation dynamics in recursive Transformers}
Loop-\(\mu\)P links growth of the residual stream to correlated updates across repeated applications \citep{loopmup}. DeepLoop examines how gradients from different executions of the same layer combine \citep{deeploop}. \citet{fullylooped} observe oscillating gradients and rapid residual growth in some deeply looped models. STARS regularizes the recurrent Jacobian \citep{stars}. \citet{rld} study prediction degradation at greater inference depth using update modulation, direction correction and clipping. Under token routing, the population changes with depth. We therefore measure how many tokens reach each pass alongside the changes made to the states that reach it.

\subsection{Residual scaling and optimization stability}
ReZero initializes a residual multiplier to zero \citep{rezero}. LayerScale learns channel-wise residual scales in vision Transformers \citep{layerscale}. Elastic Latent Recurrence learns a step size per token and channel for a recurrent transformation \citep{elr}.

Two closely related approaches also preserve the first pass. \citet{loopcount} initializes separate sigmoid gates for attention and feed-forward updates at 0.5 and studies the effect of training with different loop counts. UpLoop learns channel-wise gates for those branches when adapting pretrained models \citep{uploop}. Our gates scale the net change of a complete Transformer layer. They start at zero, can become negative and vary by recursion. We test how much is gained by letting them vary across layers as well.

\emph{This study focuses on} how token routing and learned residual gates jointly shape representations across recursive passes. To assess representation shift, we distinguish how many tokens continue, how large a residual each layer proposes and how much of that residual the model applies. To investigate the potential tension between prediction and load balancing, we examine whether balanced exits coexist with small updates and whether exit imbalance coincides with gradient fluctuations.

\clearpage
\section{Methodology}
\label{sec:method}
\subsection{Token-choice Mixture-of-Recursions}
MoR's \emph{Middle-Cycle} layout \citep{bae2025mor} applies the outer decoder layers \(F_{\rm in}\) and \(F_{\rm out}\) once each.\footnote{\label{fn:mor-code}The \href{https://github.com/raymin0223/mixture_of_recursions/tree/82c97f29cd140efa01f5cc4fe0de73a4c3b6ffd6}{Mixture-of-Recursions code} (revision \code{82c97f2}) accompanies the paper by Sangmin Bae, Yujin Kim, Reza Bayat, Sungnyun Kim, Jiyoun Ha, Tal Schuster, Adam Fisch, Hrayr Harutyunyan, Ziwei Ji, Aaron C. Courville, and Se-Young Yun. See the
\href{https://github.com/raymin0223/mixture_of_recursions/blob/82c97f29cd140efa01f5cc4fe0de73a4c3b6ffd6/model/mor_model/modeling_llama.py\#L384-L395}{Middle-Cycle layout},
\href{https://github.com/raymin0223/mixture_of_recursions/blob/82c97f29cd140efa01f5cc4fe0de73a4c3b6ffd6/model/sharing_strategy/llama.py\#L275-L311}{weight sharing},
\href{https://github.com/raymin0223/mixture_of_recursions/blob/82c97f29cd140efa01f5cc4fe0de73a4c3b6ffd6/model/mor_model/token_choice_router.py\#L265-L306}{token-choice router},
\href{https://github.com/raymin0223/mixture_of_recursions/blob/82c97f29cd140efa01f5cc4fe0de73a4c3b6ffd6/util/trainer_pt.py\#L904-L915}{training objective},
\href{https://github.com/raymin0223/mixture_of_recursions/blob/82c97f29cd140efa01f5cc4fe0de73a4c3b6ffd6/lm_eval/evaluator.py\#L274-L279}{shot-count handling}, and
\href{https://github.com/raymin0223/mixture_of_recursions/blob/82c97f29cd140efa01f5cc4fe0de73a4c3b6ffd6/lm_eval/api/task.py\#L1414}{choice normalization}.} Between them, each \emph{recursion step} applies \(F_1,\ldots,F_B\) in order. Each layer reuses its own attention, feed-forward and normalization weights across passes.

A linear router maps the output \(\mathbf{h}_t\) of \(F_{\rm in}\) at position \(t\) to \(K\) logits \(\mathbf{z}_t\). The exit depth \(d_t\) counts passes including the first, up to \(K\). The set \(A_j\) contains the positions active on pass \(j\).
\begin{equation}
  \mathbf{p}_t=\operatorname{softmax}(\mathbf{z}_t),\qquad
  d_t=\operatorname*{arg\,max}_{1\le r\le K}p_{t,r},\qquad
  A_j=\{t:d_t\ge j\}.
  \label{eq:routing}
\end{equation}
We use \emph{layer} to mean a complete Transformer decoder block. In the \(K=3\) example below, each bracket represents one pass through the same \(B=10\) middle layers. A double arrow marks where the output of \(F_{10}\) becomes the input to \(F_1\) on the next pass.
\[
\begingroup
\newcommand{\middlepass}{[F_1 \to \cdots \to F_{10}]}
\newcommand{\nextpass}{\mathrel{\textcolor[HTML]{135C91}{\Rightarrow}}}
\renewcommand{\arraystretch}{1.18}
\begin{array}{clc}
\text{Exit depth} & \text{Layer execution order} & \text{Executions}\\
d_t=1 & F_{\rm in}\to \middlepass\to F_{\rm out} & 12\\
d_t=2 & F_{\rm in}\to \middlepass\nextpass \middlepass\to F_{\rm out} & 22\\
d_t=3 & F_{\rm in}\to \middlepass\nextpass \middlepass\nextpass \middlepass\to F_{\rm out} & 32
\end{array}
\endgroup
\]
All three paths use the same 12 physical layers. Our gates act only on passes two and three. In general, a token executes \(2+B d_t\) layers, with \(A_1=\{1,\ldots,T\}\) and \(A_{j+1}\subseteq A_j\).

\subsection{Challenges of recursive representation learning}
Token-choice MoR applies the full transformation \(F_\ell\) on each visit. The shared weights can learn to produce smaller changes on later inputs, but the router specifies only a depth. This raises two concerns.

\subsubsection{Accumulation of representation shift}
\label{sec:pass_state}
For \(t\in A_j\), let \(\mathbf{u}_{t,j}\in\mathbb{R}^{d_{\rm model}}\) be the hidden-state vector of token \(t\) after the last shared layer \(F_B\) on pass \(j\), including any residual scaling. It enters \(F_1\) on the next pass if \(j<d_t\). At \(j=d_t\), the exit rule uses it to form the input to \(F_{\rm out}\) (Appendix~\ref{app:routing}, Eq.~\eqref{eq:exit}). For \(2\le j\le d_t\), summing the changes across passes gives the vector identity
\begin{equation}
 \mathbf{u}_{t,j}-\mathbf{u}_{t,1}
 =\sum_{r=2}^{j}\bigl(\mathbf{u}_{t,r}-\mathbf{u}_{t,r-1}\bigr)
 \in\mathbb{R}^{d_{\rm model}}.
 \label{eq:pass_shift}
\end{equation}
The left-hand side is the token's net \emph{representation drift}. For a hidden state or displacement \(\mathbf{v}\), the root mean square \(\rms(\mathbf{v})=\|\mathbf{v}\|_2/\sqrt{d_{\rm model}}\) measures magnitude per component. Here \(\|\cdot\|_2\) is the Euclidean norm and \(d_{\rm model}\) is the hidden dimension. Aligned changes add, while opposing changes can cancel. Local magnitudes alone cannot determine the net displacement (Appendix~\ref{app:measurement}).

\subsubsection{Potential competition between training objectives}
The training loss combines next-token cross-entropy, a load-balancing penalty and a penalty on router logits (Appendix~\ref{app:routing}).
\begin{equation}
 \mathcal L=\mathcal L_{\rm LM}+0.1\,\mathcal L_{\rm bal}+10^{-5}\mathcal L_z .
 \label{eq:training}
\end{equation}
Suppose most tokens exit after one pass. Moving some to a later exit can reduce \(\mathcal L_{\rm bal}\). If the extra transformations disrupt features useful for prediction, the same reassignment can increase \(\mathcal L_{\rm LM}\). The objectives can then favor different exit distributions.

\subsection{Decoupling update magnitude from recursion depth}
\label{sec:stabilization}
To limit representation shift and ease the potential conflict between the two objectives, we let a layer attenuate its update without changing which tokens reach it.

Each row of \(X_{\ell,j}\in\mathbb{R}^{|A_j|\times d_{\rm model}}\) is the hidden-state vector of one active token entering \(F_\ell\) on pass \(j\). Rows follow token order for causal attention. On every pass, the unscaled output and raw update are
\begin{align}
  \widetilde Y_{\ell,j}&=F_\ell(X_{\ell,j}),&
  \Delta_{\ell,j}&=\widetilde Y_{\ell,j}-X_{\ell,j}. \label{eq:recursive_delta}
\end{align}
The first pass is ungated, \(Y_{\ell,1}=\widetilde Y_{\ell,1}\). On each extra pass, the scaled output is
\begin{equation}
  \boxed{Y_{\ell,j}=X_{\ell,j}+\epsilon_{\ell,j}\Delta_{\ell,j},
       \qquad j=2,\ldots,K.}
  \label{eq:general_recursive_scaling}
\end{equation}
Within a pass, \(X_{\ell+1,j}=Y_{\ell,j}\) for \(\ell<B\). For \(t\in A_j\) and \(j\ge2\), the rows of \(X_{1,j}\) and \(Y_{B,j}\) for token \(t\) are \(\mathbf{u}_{t,j-1}\) and \(\mathbf{u}_{t,j}\), respectively (Section~\ref{sec:pass_state}). On these extra passes, the applied update satisfies
\begin{equation}
 \|Y_{\ell,j}-X_{\ell,j}\|_F=|\epsilon_{\ell,j}|\,\|\Delta_{\ell,j}\|_F,
 \label{eq:scale}
\end{equation}
where \(\|\cdot\|_F\) denotes the Frobenius norm. The same scaling holds for RMS (Section~\ref{sec:utilization}).

The router selects \(A_j\), and \(\epsilon_{\ell,j}\) scales the raw update for all active tokens. The model can adjust this coefficient without changing the chosen depth. The update still depends on the layer input and attention context.

\subsection{Learnable ReZero-style recursive residual gates}
\label{sec:rezero_recursion}
\subsubsection{Layer-and-recursion-specific ReZero}
Each pair of physical layer \(\ell\) and additional pass \(j\) has an independent scalar \(\epsilon_{\ell,j}=\alpha_{\ell,j}\). The \(B(K-1)\) scalars allow layers on the same pass to learn different strengths and signs. At \(K=3\) with ten shared layers, this adds twenty trainable scalars to Token-choice MoR.

\subsubsection{Recursion-specific ReZero}
A single scalar \(\epsilon_{\ell,j}=\beta_j\) applies to all \(B\) layers on pass \(j\). Its gradient sums contributions from those layers. The \(K-1\) scalars allow different strengths across passes even when the multiplier is shared across layers. At \(K=3\), this adds two trainable scalars.

\subsection{Initialization and gradient propagation}
All additional gates start at zero. The first pass runs at full strength, and every later layer initially passes its input through unchanged. Its input Jacobian is then the identity and its direct contribution to the shared-weight gradient is zero. The first execution still trains the shared weights. The gate itself can learn whenever the proposed residual has a nonzero inner product with the incoming gradient (Appendix~\ref{app:proof}).

We optimize the unconstrained scalars in a separate AdamW group without weight decay, using the backbone learning-rate schedule. Positive values below one attenuate the proposal, values above one amplify it, and negative values reverse it.

For the gate shared across layers, the learning signal on pass \(j\) is
\begin{equation}
 \frac{\partial\mathcal L}{\partial\beta_j}
 = \sum_{\ell=1}^{B}
 \left\langle \frac{\partial\mathcal L}{\partial Y_{\ell,j}},
                   \Delta_{\ell,j}\right\rangle_F,
 \label{eq:shared_gate}
\end{equation}
where \(\langle\cdot,\cdot\rangle_F\) denotes the Frobenius inner product, the sum of products of corresponding entries.

Layers whose proposals favor the same change in the multiplier reinforce one another. Contributions with opposite signs can cancel. Layer-specific gates allow each layer to respond separately.

\clearpage
\section{Experimental evaluation}
\label{sec:evaluation}
\subsection{Experimental setup}
We use token-choice routing in both the main experiments and the ablation study. We train all local models from scratch on the deduplicated FineWeb-Edu subset of the SmolLM corpus \citep{fineweb,smolcorpus} using the SmolLM-360M configuration \citep{smolconfig}. The main experiments follow the Middle-Cycle and recursion-wise caching settings of the published \(K=3\) Token-choice MoR model \citep[Table~3]{bae2025mor}.

The main experiments compare \emph{Layer-and-recursion-specific ReZero} and \emph{Recursion-specific ReZero} at \(K=3\) after 29.70 billion tokens. We use the published Token-choice MoR scores as a reference (Table~\ref{tab:main}). In the ablation study, we compare both ReZero variants with three locally trained baselines (Token-choice MoR, uniform scaling and normalized power-law scaling) at \(K=3,4,6\) after 1.07 billion tokens (Table~\ref{tab:short}). The \(K=3\) ReZero ablation results come from intermediate checkpoints of the two main runs.

\begin{table}[!ht]
\centering
\caption{Model geometry. Virtual depth counts the two layers outside the shared body and assumes every token executes all \(K\) recursion steps. The last two columns count gates for Layer-and-recursion-specific ReZero and Recursion-specific ReZero, respectively. Both gated \(K=3\) models continue to step 14,161.}
\label{tab:geometry}
\small
\renewcommand{\arraystretch}{1.25}
\begin{tabular}{@{}rrrrr@{}}
\toprule
Maximum \(K\) & Virtual depth & Body layers \(B\) & Gates \( \alpha_{\ell,j} \) & Gates \( \beta_j \)\\
\midrule
3 & 32 & 10 & 20 & 2\\
4 & 34 &  8 & 24 & 3\\
6 & 32 &  5 & 25 & 5\\
\bottomrule
\end{tabular}
\end{table}

\paragraph{Baselines and controls.}
Token-choice MoR applies each layer at full strength. Uniform scaling divides a unit coefficient mass equally among the \(K-1\) extra passes. Normalized power-law scaling assigns weights proportional to \(1/j\) over those passes (Appendix~\ref{app:fixed_recursive_scaling}). Both fixed methods and both learned methods use the same exit rule. Token-choice MoR also weights the chosen state by the routing probability and adds it to the router input (Appendix~\ref{app:routing}). Comparing learned and fixed scaling therefore holds the exit rule constant. Comparing either with Token-choice MoR measures the combined change.

\paragraph{Training budgets.}
Each update uses 1,024 sequences of 2,048 tokens. We evaluate all 15 runs at step 512 (1,073,741,824 tokens) and both main runs again at step 14,161 (29,697,769,472 tokens). We account for differences in executed work separately (Appendix~\ref{app:work}). Short runs retain the original learning-rate schedule. We report paired differences for one seed (Appendix~\ref{app:evaluation}).

\paragraph{Evaluation protocol.}
The primary endpoint is held-out FineWeb negative log-likelihood (NLL) in nats per predicted token. We evaluate all 17 local checkpoints on the same 500 packed sequences of 2,048 tokens each from the released test set \citep{finewebtest}. We evaluate both full-budget checkpoints without in-context demonstrations, matching the zero-shot setting of the published MoR results \citep{bae2025mor}. The six-family mean gives equal weight to LAMBADA, HellaSwag, PIQA, WinoGrande, ARC and MMLU. ARC averages Easy and Challenge. Appendix~\ref{app:evaluation} describes the zero-shot protocol, scoring rules and sample counts.

\subsection{Language modeling and downstream performance}
\label{sec:full}
Sharing gates across layers reduces FineWeb NLL from 2.8679 to 2.8615 and raises mean accuracy from 40.96\% to 41.22\% (Table~\ref{tab:main}). It also reduces the number of trainable scalars added to Token-choice MoR from 20 to 2.

\begin{table}[!ht]
\centering
\caption{Published results from \citet[Table~3]{bae2025mor} and our two \(K=3\) runs. The upper panel reports non-embedding parameters (millions), training tokens (billions), work (\(10^{18}\) FLOPs) and FineWeb NLL. Published work follows the authors' convention. Local estimates count forward operations. The lower panel reports zero-shot accuracy (\%) for all models (Appendix~\ref{app:evaluation}). We compute local means from unrounded scores.}
\label{tab:main}
\renewcommand{\arraystretch}{1.3}
\begin{tabular*}{\linewidth}{@{\extracolsep{\fill}}lrrrr@{}}
\toprule
Model & Parameters & Tokens & Work & FineWeb \(\downarrow\)\\
\midrule
Vanilla \citep{bae2025mor} & 315 & 20 & 16.5 & 2.7824\\
Token-choice MoR, \(K=3\) \citep{bae2025mor} & 118 & 30 & 16.5 & 2.9163\\
\midrule
Layer-and-recursion-specific ReZero & 118 & 30 & 18.3 & 2.8679\\
Recursion-specific ReZero & 118 & 30 & 18.2 & \textbf{2.8615}\\
\bottomrule
\end{tabular*}

\medskip
\begin{tabular*}{\linewidth}{@{\extracolsep{\fill}}lrrrrrrr@{}}
\toprule
Model & LD & HS & PQ & WG & ARC & MMLU & Mean \(\uparrow\)\\
\midrule
\multicolumn{8}{@{}l}{\emph{Published zero-shot results}}\\
Vanilla & 32.0 & 37.8 & 65.6 & 50.5 & 39.6 & 28.0 & 42.3\\
Token-choice MoR & 27.6 & 34.1 & 63.8 & 50.6 & 37.4 & 26.8 & 40.0\\
\midrule
\multicolumn{8}{@{}l}{\emph{Local zero-shot results}}\\
Layer-and-recursion-specific ReZero & \textbf{28.0} & \textbf{35.3} & \textbf{65.9} & 50.5 & 38.8 & \textbf{27.2} & 41.0\\
Recursion-specific ReZero & 27.8 & 35.2 & 65.3 & \textbf{52.2} & \textbf{39.6} & \textbf{27.2} & \textbf{41.2}\\
\bottomrule
\end{tabular*}
\par\medskip
\begin{minipage}{\linewidth}\small
\emph{Note.} Bold marks the lowest NLL and highest accuracies among the three token-choice models with 118M non-embedding parameters, including ties after rounding. We exclude Vanilla from this ranking because it uses no recursion and has 315M non-embedding parameters. We include it as a larger reference model.
\end{minipage}
\end{table}

Layer-and-recursion-specific ReZero leads on four families, including MMLU (27.21\% versus 27.16\%). Recursion-specific ReZero gains 1.74 points on WinoGrande and 0.79 on ARC, giving it the higher mean. Both models assign about one third of tokens to each exit in the last interval.

\newpage
Compared with the published Token-choice MoR result, the two variants lower NLL by 0.0484 and 0.0548 nats and raise mean zero-shot accuracy by about 1.0 and 1.2 percentage points. Both NLLs remain above the published Vanilla result. The studies use different compute accounting and may have used different FineWeb test sequences.

\paragraph{Gate sharing across training budgets.}
At \(K=3\), Layer-and-recursion-specific ReZero leads by 0.0216 nats after 1.07 billion tokens (Table~\ref{tab:short}). After 29.70 billion tokens, Recursion-specific ReZero leads by 0.0064 nats (Table~\ref{tab:main}). This reversal suggests that the relative advantage of the two gate parameterizations can change over the course of training.

\subsection{Early-training ablation studies}
\label{sec:short}
Both learned variants achieve lower held-out NLL than all three baselines at every \(K\) (Table~\ref{tab:short}). Layer-and-recursion-specific ReZero leads at \(K=3,6\) and Recursion-specific ReZero at \(K=4\).

At \(K=6\), Layer-and-recursion-specific ReZero and Recursion-specific ReZero achieve held-out NLLs of 4.0113 and 4.0127, respectively, compared with 4.0864 for power-law scaling and 4.8375 for Token-choice MoR. The two ReZero variants and power-law scaling execute 20.61--20.70 token-layers per input token, versus 16.86 for Token-choice MoR (Appendix~\ref{app:work}).

\begin{table}[!t]
\centering
\caption{Held-out FineWeb NLL at step 512 (1.074B input tokens). \(D\) is the method's NLL minus the local Token-choice MoR NLL at the same depth. Negative values favor the method. Differences use unrounded losses. Bold marks the lowest NLL at each depth.}
\label{tab:short}
\small
\begin{tabular*}{\linewidth}{@{\extracolsep{\fill}}lrrrrrr@{}}
\toprule
&\multicolumn{2}{c}{\(K=3\)}&\multicolumn{2}{c}{\(K=4\)}&\multicolumn{2}{c}{\(K=6\)}\\
\cmidrule(lr){2-3}\cmidrule(lr){4-5}\cmidrule(lr){6-7}
Method & NLL \(\downarrow\) & \(D\) & NLL \(\downarrow\) & \(D\) & NLL \(\downarrow\) & \(D\)\\
\midrule
Token-choice MoR & 4.1215 & 0 & 4.2643 & 0 & 4.8375 & 0\\
Uniform & 4.2584 & \(+0.1369\) & 4.1557 & \(-0.1086\) & 4.1452 & \(-0.6922\)\\
Power law & 4.2165 & \(+0.0951\) & 4.1289 & \(-0.1354\) & 4.0864 & \(-0.7511\)\\
Layer-and-recursion-specific ReZero & \textbf{4.0526} & \(-0.0689\) & 4.0140 & \(-0.2503\) & \textbf{4.0113} & \(-0.8261\)\\
Recursion-specific ReZero & 4.0741 & \(-0.0473\) & \textbf{4.0079} & \(-0.2564\) & 4.0127 & \(-0.8247\)\\
\bottomrule
\end{tabular*}
\end{table}

\begin{figure}[!ht]
\centering
\includegraphics[width=.95\linewidth]{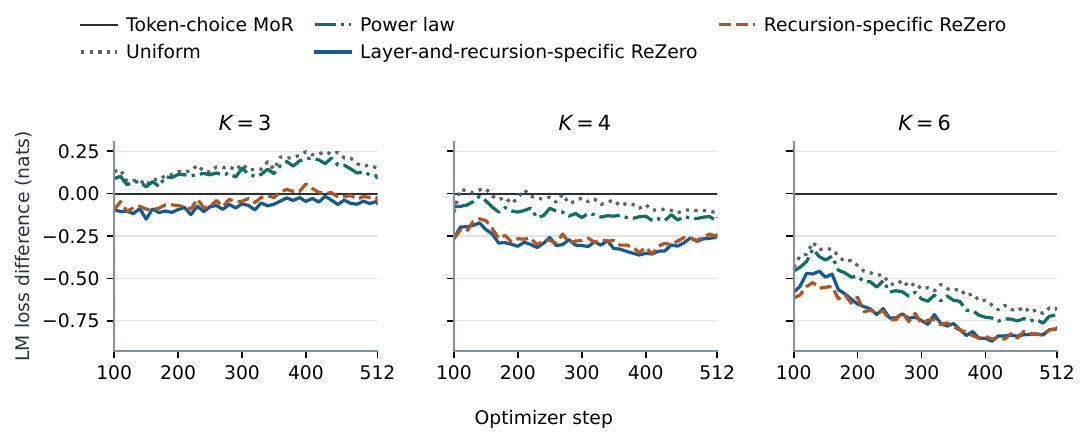}
\caption{Training LM loss minus local Token-choice MoR loss at the same \(K\) and step. Negative values favor the variant. The 43 intervals end at steps \(100,110,\ldots,510,512\). Losses exclude router penalties.}
\label{fig:early}
\end{figure}

\newpage
Figure~\ref{fig:early} shows that at \(K=3\), both fixed scaling methods generally trail Token-choice MoR after warmup. At \(K=6\), all four scaling methods achieve lower training loss than Token-choice MoR early in training, and the two learned variants track each other closely.

\subsection{Increasing NLL Gains with Recursion Depth}
For both ReZero variants, the NLL advantage over Token-choice MoR widens as the maximum recursion depth \(K\) increases (Table~\ref{tab:short}). At \(K=3,4,6\), Layer-and-recursion-specific ReZero reduces held-out NLL by 0.0689, 0.2503 and 0.8261 nats, respectively. The corresponding reductions for Recursion-specific ReZero are 0.0473, 0.2564 and 0.8247 nats.

The gap widens most between \(K=4\) and \(K=6\). Token-choice MoR's NLL rises from 4.2643 to 4.8375, while both ReZero variants stay near 4.01. We measure each gain against Token-choice MoR at the same \(K\) because the number of shared layers also changes with depth, from ten to eight to five (Table~\ref{tab:geometry}).

\clearpage
\section{Mechanistic analysis of recursive training dynamics}
\label{sec:analysis}
A decision to continue has two consequences during training. The token receives another sequence of transformations, and its loss contributes to the gradients of the layers it visits. In turn, training the layers upstream of the router changes the features on which later routing decisions depend. Within a forward pass the route is already set. Across optimizer updates the routing distribution can change along with the representations.

We first ask whether the gates limit local representation shift when similar fractions of tokens reach each pass. We then examine whether balanced exits can coexist with small updates and how imbalance relates to gradient fluctuations. The 43 early intervals in Figure~\ref{fig:early} allow comparisons at a common token budget. The two longer runs show how these patterns evolve.

\subsection{Recursive depth utilization versus update magnitude}
\label{sec:utilization}
For layer \(\ell\) on pass \(j\), let \(n\) denote the total number of sampled token positions in a reporting interval (Appendix~\ref{app:measurement}). We stack their hidden states or updates as rows of \(V\in\mathbb{R}^{n\times d_{\rm model}}\) and compute
\[
 \rms(V)=
 \sqrt{\frac{1}{n\,d_{\rm model}}\sum_{i=1}^{n}\sum_{k=1}^{d_{\rm model}} V_{ik}^{2}}
 =\frac{\|V\|_F}{\sqrt{n\,d_{\rm model}}}.
\]
Let \(\widehat X_{\ell,j}\) and \(\widehat Y_{\ell,j}\) contain the same sampled positions from the layer input and output. For nonzero input RMS, the relative update magnitude and its median across \(B\) shared layers are
\[
 R_{\ell,j}=\frac{\rms(\widehat Y_{\ell,j}-\widehat X_{\ell,j})}{\rms(\widehat X_{\ell,j})}
 =\frac{\|\widehat Y_{\ell,j}-\widehat X_{\ell,j}\|_F}{\|\widehat X_{\ell,j}\|_F},
 \qquad r_j=\operatorname*{median}_{1\leq\ell\leq B} R_{\ell,j}.
\]
Let \(q_j\) be the fraction of tokens reaching pass \(j\) in a reporting interval. The mean depth \(\bar d\), total reach-weighted relative update \(U\) and strength per extra visit \(S\) are
\begin{equation}
 \bar d=\sum_{j=1}^K q_j,\qquad
 U=\sum_{j=2}^K q_j r_j,\qquad
 S=\frac{U}{\bar d-1}\quad(\bar d>1).
 \label{eq:strength}
\end{equation}

Only \(\bar d\) includes the first pass. \(U\) and \(S\) weight local magnitudes by reach. Neither measures net displacement (Eq.~\eqref{eq:pass_shift}), since opposing updates contribute even when they cancel.

\begin{table}[!ht]
\centering
\caption{Medians over 43 intervals. We compute \(S\) and \(U\) as percentages of local input RMS before taking medians, so the median of \(U\) can differ from the product of the medians of \(S\) and \(\bar d-1\).}
\label{tab:strength}
\small
\renewcommand{\arraystretch}{1.10}
\setlength{\tabcolsep}{2pt}
\begin{tabular*}{\linewidth}{@{\extracolsep{\fill}}lrrrrrrrrr@{}}
\toprule
&\multicolumn{3}{c}{\(K=3\)} &\multicolumn{3}{c}{\(K=4\)} &\multicolumn{3}{c}{\(K=6\)}\\
\cmidrule(lr){2-4}\cmidrule(lr){5-7}\cmidrule(l){8-10}
Method & \(\bar d\) & \(S\) & \(U\) & \(\bar d\) & \(S\) & \(U\) & \(\bar d\) & \(S\) & \(U\)\\
\midrule
Token-choice MoR & 1.685 & 3.71 & 2.62 & 1.789 & 4.26 & 3.54 & 2.448 & 5.18 & 7.59\\
Uniform & 2.000 & 3.05 & 3.05 & 2.500 & 2.19 & 3.26 & 3.497 & 2.07 & 5.16\\
Power law & 1.999 & 3.46 & 3.45 & 2.499 & 2.43 & 3.66 & 3.500 & 2.27 & 5.67\\
Layer-and-recursion-specific ReZero & 2.001 & 0.47 & 0.48 & 2.499 & 0.61 & 0.92 & 3.502 & 1.31 & 3.28\\
Recursion-specific ReZero & 2.000 & 0.51 & 0.51 & 2.502 & 0.53 & 0.80 & 3.500 & 0.71 & 1.76\\
\bottomrule
\end{tabular*}
\end{table}

Both ReZero variants have lower \(S\) and \(U\) than all three baselines at each \(K\) (Table~\ref{tab:strength}). At \(K=6\), the four scaling methods average about 3.50 passes per token, yet median \(S\) falls from 2.27\% for power-law scaling to 1.31\% and 0.71\% for the two ReZero variants.

At \(K=3\), uniform scaling lowers \(S\) from 3.71\% to 3.05\% relative to Token-choice MoR. More tokens continue, so \(U\) rises from 2.62\% to 3.05\% despite the smaller updates per visit.

\clearpage
\subsection{Mitigating local representation shift}
\label{sec:local}
The applied update \(Y_{\ell,j}-X_{\ell,j}\) equals the raw update \(\Delta_{\ell,j}=F_\ell(X_{\ell,j})-X_{\ell,j}\) on the first pass and on every pass of Token-choice MoR. The four scaling methods apply \(\epsilon_{\ell,j}\Delta_{\ell,j}\) on later passes (Section~\ref{sec:stabilization}). Hats mark the same \(n\) sampled rows (Section~\ref{sec:utilization}). We compare \(\rms(\widehat\Delta_{\ell,j})\) and \(\rms(\widehat Y_{\ell,j}-\widehat X_{\ell,j})\) before exit weighting.

For nonzero \(\widehat X_{\ell,j}\) and \(\widehat Y_{\ell,j}\), the pooled input--output angle is
\[
 \theta_{\ell,j}=\arccos\!\left(
 \frac{\langle\widehat X_{\ell,j},\widehat Y_{\ell,j}\rangle_F}
 {\|\widehat X_{\ell,j}\|_F\,\|\widehat Y_{\ell,j}\|_F}
 \right).
\]
Here \(\langle\cdot,\cdot\rangle_F\) is the Frobenius inner product. Smaller angles indicate closer directional alignment. We compute the angle from the logged RMS values of the input, output and applied update (Appendix~\ref{app:angles}, Eq.~\eqref{eq:local_geometry}) and report it in degrees.
\begin{figure}[!ht]
\centering
\includegraphics[width=.73\linewidth]{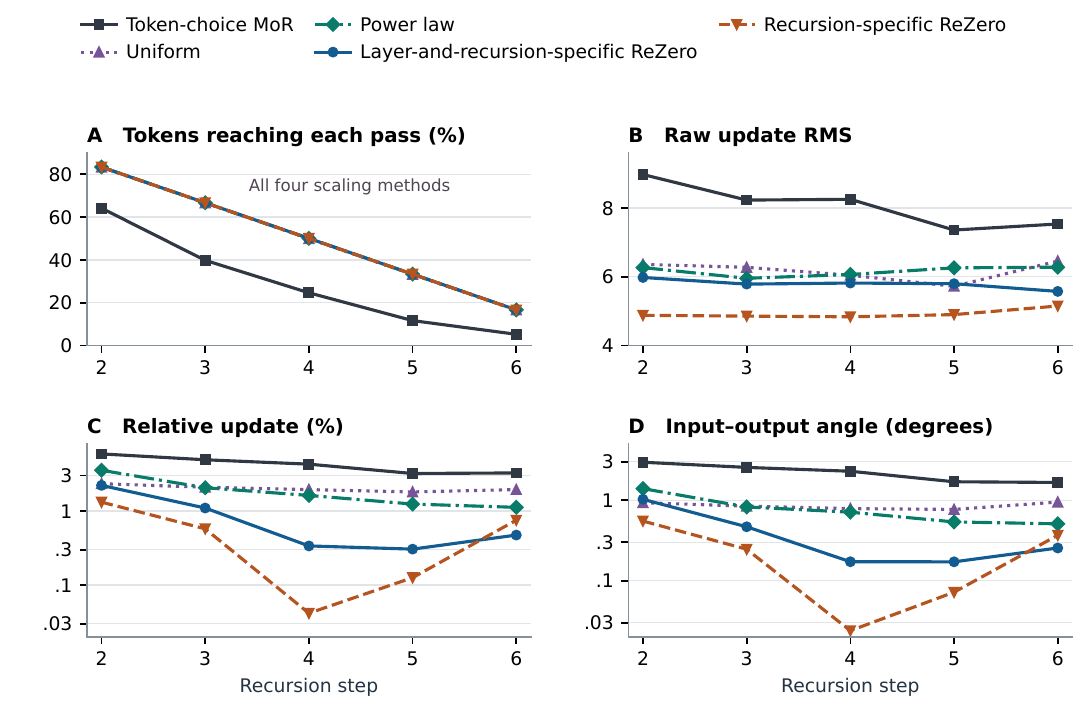}
\caption{Routing and updates at \(K=6\). A shows median reach over 43 intervals. The four scaling curves overlap. B--D take medians over five layers, then over intervals. C and D use logarithmic vertical axes.}
\label{fig:coupling}
\end{figure}

\subsubsection{Raw and applied update magnitudes}
At \(K=4\), about 25\% of tokens reach pass four under power-law scaling, Layer-and-recursion-specific ReZero and Recursion-specific ReZero. Their median raw RMS values are similar (5.60, 5.38 and 5.43). The corresponding median applied RMS values are 1.30, 0.22 and 0.08.
\subsubsection{Relative update magnitude}
At maximum depths \(K=3,4,6\), the extra passes \(j=2,\ldots,K\) give 10 pairs \((K,j)\). For each pair, both ReZero variants have lower median applied RMS and relative update magnitude than all three baselines (Table~\ref{tab:passes}). At \(K=6\), this holds even when nearly identical fractions of tokens reach each pass under all four scaling methods (Figure~\ref{fig:coupling}).
\subsubsection{Directional changes}
On pass four at \(K=4\), median angles follow the same ordering as applied RMS (\(0.72^\circ\), \(0.22^\circ\), \(0.08^\circ\)). Both variants have smaller median angles than all three baselines for nine of ten \((K,j)\) pairs. On pass two at \(K=6\), Layer-and-recursion-specific ReZero makes a smaller relative update than uniform scaling (2.21\% versus 2.33\%) but yields a larger angle (\(1.03^\circ\) versus \(0.93^\circ\)).
\clearpage
\subsection{Routing balance and potential competition between objectives}
\label{sec:balance}
\begin{figure}[!ht]
\centering
\includegraphics[width=.79\linewidth]{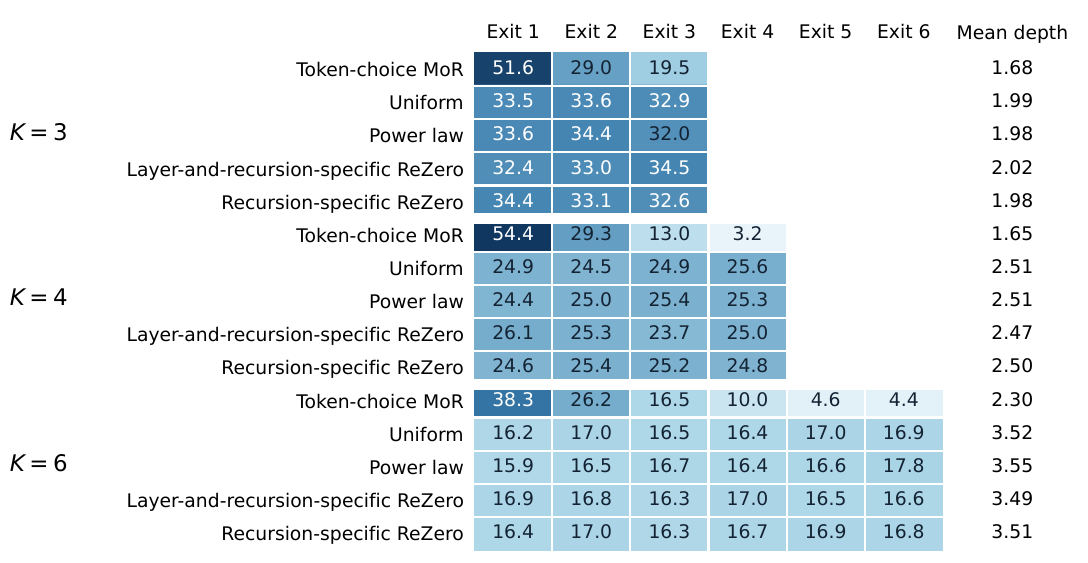}
\caption{Exit percentages for steps 511--512. Each token counts once. Blank cells exceed \(K\). Mean depth uses unrounded fractions. Table~\ref{tab:work} reports cumulative work.}
\label{fig:exits}
\end{figure}

All five methods use the same load-balancing coefficient of \(0.1\). The penalty encourages equal exit shares without enforcing quotas. At \(K=6\), exit one attracts the most tokens in 45 of the 52 early reports for Token-choice MoR. In the last interval, 38.3\% exit on pass one and 4.4\% on pass six (Figure~\ref{fig:exits}). \citet[Sec.~4.2 and Appendix~I.3]{bae2025mor} also report prolonged imbalance during training.

The same difference appears across the 43 intervals after warmup. Median normalized exit entropy is 0.930, 0.846 and 0.887 for Token-choice MoR at \(K=3,4,6\), respectively. It exceeds 0.9999 for all twelve runs with fixed or learned scaling (Appendix~\ref{app:routing}). This balance is common to all four methods that share the modified exit rule. Learning the gate is therefore unnecessary for the near-uniform exit frequencies observed here.

The strength of the final update distinguishes these methods. On pass six the scaled models process about one token in six, but the two learned variants apply smaller relative updates than either fixed rule (Figure~\ref{fig:coupling}). A model can thus allocate tokens evenly across exits while limiting changes on deeper routes. Preserving useful features on these routes could ease the tension between prediction and load balancing.

\subsection{Gradient fluctuations and optimization dynamics}
\label{sec:grad}
We next ask whether intervals with uneven exit fractions also show larger or more variable gradients. We measure imbalance by \(I=1-H_{\rm exit}\), where \(H_{\rm exit}\) is the normalized entropy of the hard exit fractions (Appendix~\ref{app:routing}, Eq.~\eqref{eq:reach}). Uniform exits give \(I=0\), and a single occupied exit gives \(I=1\). Let \(\tau\) index successive training reports. We pair each interval's imbalance \(I_\tau\) with the global gradient norm \(G_\tau\) at its final step. We measure fluctuations by the absolute change in log gradient norm, \(\delta_\tau=|\log G_\tau-\log G_{\tau-1}|\).

\paragraph{Early training.}
Token-choice MoR has the most imbalanced exits at each \(K\). Yet at every depth at least one scaling method has a higher 95th percentile of \(G\). Across the 15 runs, the within-run Spearman correlation \(\rho_\delta\) between \(I_\tau\) and \(\delta_\tau\) ranges from \(-0.219\) to \(+0.355\) (Table~\ref{tab:gradients}). We find no consistent association between imbalance and the magnitude of successive fluctuations.

\begin{figure}[!ht]
\centering
\includegraphics[width=.94\linewidth]{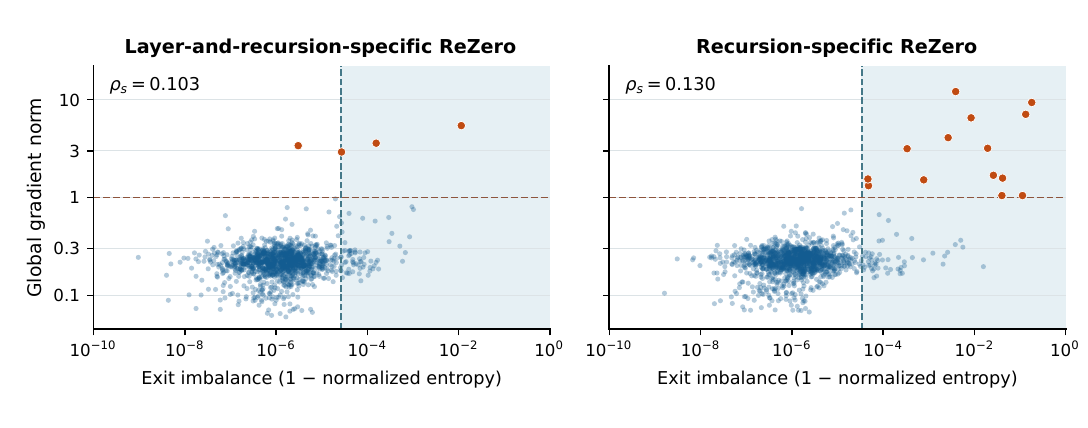}
\caption{Exit imbalance and global gradient norm after step 512, on logarithmic axes. Shading marks the most imbalanced 5\% of intervals. Orange points exceed 1. Spearman's \(\rho_s\) uses every report.}
\label{fig:gradient_tail}
\end{figure}

\clearpage
\paragraph{Full-budget runs.}
In the 1,374 reports per run after step 512, the rank correlations between \(I\) and \(G\) are 0.103 for Layer-and-recursion-specific ReZero and 0.130 for Recursion-specific ReZero. Large gradients occur disproportionately in the most imbalanced intervals (Figure~\ref{fig:gradient_tail}).

The 5\% most imbalanced intervals contain three of four reported norms above the clipping threshold of 1 for Layer-and-recursion-specific ReZero and all fourteen for Recursion-specific ReZero. Most norms in this group of 69 intervals per run still lie below the threshold. During the largest recorded loss increase for the layer-specific gates, the gradient norm rose from 0.21 to 3.59 while the third-exit share changed by 0.80 percentage points (Figure~\ref{fig:spike}). These observations suggest an association between routing imbalance and gradient spikes (Appendix~\ref{app:dynamics}).

\subsection{Connecting training dynamics to predictive performance}
\label{sec:synthesis}
At \(K=6\), the four scaling methods have similar average depth and executed work. The two learned variants achieve lower NLL with smaller updates per extra visit (Table~\ref{tab:synthesis}). Yet Recursion-specific ReZero has the smallest \(S\) and Layer-and-recursion-specific ReZero has the lowest NLL. This ordering suggests that the choice of which updates to attenuate deserves as much attention as their average magnitude.

\begin{table}[!ht]
\centering
\caption{Early ablations at \(K=6\). We report medians over 43 intervals for \(\bar d\) and \(S\) (Section~\ref{sec:utilization}). Work counts executed token-layers per input token through step 512. NLL is measured at that checkpoint.}
\label{tab:synthesis}
\small
\begin{tabular*}{\linewidth}{@{\extracolsep{\fill}}lrrrr@{}}
\toprule
Method & Mean depth \(\bar d\) & \(S\) (\%) & Work & FineWeb NLL \(\downarrow\)\\
\midrule
Token-choice MoR & 2.448 & 5.18 & 16.86 & 4.8375\\
Uniform & 3.497 & 2.07 & 20.71 & 4.1452\\
Power law & 3.500 & 2.27 & 20.61 & 4.0864\\
Layer-and-recursion-specific ReZero & 3.502 & 1.31 & 20.65 & \textbf{4.0113}\\
Recursion-specific ReZero & 3.500 & 0.71 & 20.70 & 4.0127\\
\bottomrule
\end{tabular*}
\end{table}

Uniform and power-law scaling offer a second check. Uniform scaling gives a smaller \(S\) than power-law scaling but higher NLL. Thus neither balanced exits nor smaller updates alone account for the observed ranking. Unlike uniform and power-law scaling, the learned gates allow update coefficients to vary nonmonotonically across recursive passes and even reverse the direction of a proposed update (Appendix~\ref{sec:learned_gates}). This flexibility may help the model preserve useful representations while selectively refining them on subsequent passes.

\clearpage
\section{Limitations}
\label{sec:limitations}
\subsection{Limits of the measurements}
The reported angles describe local changes in pooled samples. A token can experience several small rotations in the same direction or opposing rotations that cancel. Estimating its cumulative shift and the change in its prediction would require paired states and intermediate predictions. Similarly, a global gradient norm contains no information about the angle between the language-model and load-balancing gradients.

\subsection{Generalization across models and routing strategies}
Our local comparisons use one seed per configuration and one model family. Only the two \(K=3\) gated runs continue to the full budget and receive downstream evaluation. The full-budget Token-choice MoR reference comes from a separate study. Larger models and repeated runs would test whether the observed ordering persists. Expert-choice routing raises a further question because a change to one pass can affect which tokens the next pass selects.

\section{Conclusion}
To mitigate representation shift and reduce potential conflict between next-token prediction and load balancing, we decouple update magnitude from recursion depth. Our two ReZero-style gates learn how much of each repeated layer's proposed update to apply. Both lower early FineWeb NLL relative to all three baselines at \(K=3,4,6\). At \(K=3\), Recursion-specific ReZero achieves 2.8615 NLL and 41.22\% mean zero-shot accuracy with two additional trainable scalars. At similar depths, the learned gates yield smaller local shifts while allowing stronger updates to resume on later passes.

Future work could explore how adaptive routing and recursive updates to token representations influence one another across passes~\citep{adaponderlm}. Studying this interaction across model sizes could reveal whether transferring gate values from smaller models helps larger models achieve comparable performance with fewer training tokens.

\clearpage
\appendix
\section{Mathematical properties of recursive residual gates}
\label{app:proof}\label{app:rezero_recursion}
\subsection{Identity at initialization}
For every selected token and every layer on pass \(j\ge2\), setting \(\epsilon_{\ell,j}=0\) in Eq.~\eqref{eq:general_recursive_scaling} gives \(Y_{\ell,j}=X_{\ell,j}\). Composing the \(B\) identities preserves the active rows. Exited tokens retain their states. Induction over \(j\) gives the first-pass sequence at the end of the recursive body for any nested active sets. The extra passes still consume compute.

In our experiments the reference is the randomly initialized one-pass body. With compatible pretrained weights, identical inputs, positions and masks would preserve that body's output. Tying previously distinct layers can itself change the one-pass computation.

\subsection{Gate gradients and repeated use of shared weights}
Holding the hard route fixed in a backward pass and denoting the incoming adjoint by \(G_{\ell,j}=\partial\mathcal L/\partial Y_{\ell,j}\), the local contribution to the gradient of \(\alpha_{\ell,j}\) is
\begin{equation}
 \frac{\partial\mathcal L}{\partial\alpha_{\ell,j}}
   = \langle G_{\ell,j},\Delta_{\ell,j}\rangle_F.
 \label{eq:gate_grad}
\end{equation}
The inner product sums over selected tokens and hidden coordinates. A shared \(\beta_j\) sums these contributions over layers. Even at zero gate, the inner product can be nonzero, so training still requires evaluation of the proposal.

For one layer on pass \(j\ge2\), write \(X=X_{\ell,j}\), \(Y=Y_{\ell,j}\) and \(F=F_\ell\). Let \(\phi_\ell\) denote the shared weights of \(F_\ell\) and \(J_v\) the Jacobian with respect to \(v\). Holding the gate fixed gives
\begin{equation}
 J_X Y=I+\epsilon_{\ell,j}(J_X F-I),\qquad
 J_{\phi_\ell}Y=\epsilon_{\ell,j}J_{\phi_\ell}F ,
 \label{eq:jacobian}
\end{equation}
where \(I\) is the identity on the input coordinates.
At initialization, each extra visit passes gradients through unchanged and contributes zero directly to the shared weights. Thereafter, Jacobians multiply along the route and contributions to shared weights add across visits \citep{deeploop}. Initial identity does not guarantee later contraction.

\section{Fixed recursive residual scaling}
\label{sec:controls}
\label{app:fixed_recursive_scaling}
Loop-\(\mu\)P scales residual branches inversely with loop count \citep{loopmup}. LayerNorm Scaling applies inverse-square-root decay to normalization outputs by layer depth \citep{lnscaling}. Our fixed controls instead scale complete layer residuals across additional passes.

Let \(\Lambda_R\ge0\) be the aggregate coefficient mass assigned to the \(K-1\) possible extra visits of one physical layer. For \(K>1\), uniform and normalized power-law scaling use, respectively,
\begin{align}
 \epsilon^{\rm unif}_{\ell,j}
   &=\frac{\Lambda_R}{K-1}, \label{eq:uniform_residual_scaling}\\
 \epsilon^{\rm power}_{\ell,j}
   &=\Lambda_R \frac{j^{-\zeta}}{\sum_{r=2}^{K}r^{-\zeta}},\qquad
     \zeta\ge0,\quad j=2,\ldots,K. \label{eq:normalized_power_scaling}
\end{align}
Both rules give \(\sum_{j=2}^{K}\epsilon_{\ell,j}=\Lambda_R\) for \(K>1\). Setting \(\zeta=0\) recovers uniform scaling. We use \(\Lambda_R=\zeta=1\), giving \((1/2,1/2)\) and \((3/5,2/5)\) at \(K=3\). Only passes through \(d_t\) contribute for token \(t\). With \(K=1\) there are no extra visits. The sum fixes coefficient mass. Displacement depends on the proposals and their directions.

\clearpage
\section{Experimental and reproducibility details}
\label{app:evaluation}
\subsection{Model configurations and training}
We trained all 15 local models on Huawei Ascend 910B1 neural processing units (NPUs) with seed 1234, including both full-budget runs in Table~\ref{tab:main}. We pack training text with the SmolLM tokenizer. The data source is \code{HuggingFaceTB/smollm-corpus}, configuration \code{fineweb-edu-dedup}. The test prefix comes from \code{kimyuji/fineweb-test}. The paper presets use bfloat16, AdamW with learning rate \(3\times10^{-3}\), \(\beta_1=0.9\), \(\beta_2=0.95\), weight decay \(0.1\) on the decay group, and maximum global gradient norm \(1\). The learning-rate schedule begins with 86 warmup updates and holds the learning rate constant until linear decay begins. The linear decay has 2,832 updates in the \(K=3\) and derived \(K=6\) schedule and 2,843 in the \(K=4\) schedule. Early stopping leaves the schedule horizon intact.

We use the released 34-layer layout at \(K=4\) and six passes through five shared middle layers at \(K=6\). The two outer layers always execute once. The \(K=3\) ablation checkpoints for the two learned methods belong to the same trajectories as the main results. Across 15 training runs this gives 17 local evaluations at the two budgets.

\subsection{Language modeling and downstream metrics}
All local models use the same 500 packed FineWeb sequences for local NLL evaluation. We average negative log-likelihood over the scored next tokens. For downstream accuracy, each task family contributes one sixth of the reported mean. ARC contributes the mean of its Easy and Challenge scores.
The downstream harness uses the released task definitions for LAMBADA \citep{lambada}, HellaSwag \citep{hellaswag}, PIQA \citep{piqa}, WinoGrande \citep{winogrande}, ARC \citep{arc}, and MMLU \citep{mmlu} in its continuation formulation. The run manifest records shot counts, task versions and sample counts. HellaSwag, PIQA and the two ARC splits normalize candidate log-likelihood by target byte length. Other columns use the corresponding task accuracy. LD, HS, PQ and WG in Table~\ref{tab:main} abbreviate the first four task names. Each task-family score is expressed as a percentage before averaging.

\subsection{Zero-shot protocol and normalization}
Table~3 of \citet{bae2025mor} labels the downstream results as few-shot. Sangmin~Bae (personal communication) confirmed that the authors used zero in-context demonstrations for all downstream tasks. We therefore report those scores as zero-shot in Table~\ref{tab:main}. Our evaluation also uses zero demonstrations throughout, including all 57 MMLU subjects.

For length-normalized scores, we follow the paper's byte convention. The released evaluator (see footnote~\ref{fn:mor-code}) counts characters. These lengths can differ for non-ASCII choices.

\subsection{Sample counts and ARC scores}
The harness scored 5,153 LAMBADA examples, 10,042 HellaSwag examples, 1,838 PIQA examples, 1,267 WinoGrande examples, 2,376 ARC-Easy examples, 1,172 ARC-Challenge examples and 14,042 MMLU questions across 57 subjects. MMLU weights subjects by sample count. The respective accuracies of Layer-and-recursion-specific ReZero and Recursion-specific ReZero were 51.52\% and 51.81\% on ARC-Easy and 26.02\% and 27.30\% on ARC-Challenge. All differences and family means use unrounded scores.

\clearpage
\section{Routing and optimization objectives}
\label{app:routing}
\subsection{Training losses and depth utilization}
The linear router uses a softmax with temperature one and no routing warmup. For a batch of \(N\) tokens let \(f_r=N^{-1}\sum_t\mathbf{1}[d_t=r]\) be the hard exit fraction and \(\bar p_r=N^{-1}\sum_t p_{t,r}\) be the mean routing probability. For the objective in Eq.~\eqref{eq:training}, the auxiliary losses are
\begin{equation}
 \mathcal L_{\rm bal}=K\sum_{r=1}^K f_r\bar p_r,\qquad
 \mathcal L_z=\frac{1}{N}\sum_{t=1}^{N}
 \left(\log\sum_{r=1}^K \exp z_{t,r}\right)^2 .
 \label{eq:aux}
\end{equation}
For diagnostics we pool the hard counts across workers and microbatches within each reporting interval. Using the resulting exit fractions, we compute reach and normalized exit entropy
\begin{equation}
 q_j=\sum_{r=j}^K f_r,\qquad
 H_{\rm exit}=-\frac{\sum_{r=1}^K f_r\log f_r}{\log K},\qquad 0\log 0=0.
 \label{eq:reach}
\end{equation}
These statistics describe aggregate use of the exits. Equal shares can arise from many different assignments of tokens, regardless of whether the chosen depths benefit prediction.

\subsection{Exit rules}
Let \(\mathbf{u}_{t,d_t}\) denote the state of token \(t\) after its chosen pass, before applying the exit rule. The state \(\mathbf{s}_t\) supplied to \(F_{\rm out}\) is
\begin{equation}
 \mathbf{s}_t =
 \begin{cases}
 \mathbf{h}_t+p_{t,d_t}\mathbf{u}_{t,d_t} & \text{for Token-choice MoR \citep{bae2025mor}},\\
 \mathbf{u}_{t,d_t} & \text{for both fixed rules and both ReZero variants}.
 \end{cases}
 \label{eq:exit}
\end{equation}
Token-choice MoR scales the chosen state and adds it to \(\mathbf{h}_t\). Both fixed rules and both learned variants pass the chosen state to the last layer. All measurements of internal updates precede this step.

\subsection{Gradient paths and remaining coupling}
Let \(\mathbf{g}_t=\nabla_{\mathbf{s}_t}\mathcal L_{\rm LM}\) and let \(\mathbf{e}_d\) denote the \(d\)-th basis vector. With the hard choices fixed, Token-choice MoR's probability-weighted exit in Eq.~\eqref{eq:exit} gives
\begin{equation}
 \nabla_{\mathbf{z}_t}\mathcal L_{\rm LM}
   = \langle \mathbf{g}_t,\mathbf{u}_{t,d_t}\rangle\,p_{t,d_t}(\mathbf{e}_{d_t}-\mathbf{p}_t).
 \label{eq:router_gradient}
\end{equation}
This gradient measures sensitivity to the weight on the chosen state.

Under direct replacement, \(\nabla_{\mathbf{z}_t}\mathcal L_{\rm LM}=\mathbf{0}\) through the hard choice. The balancing and router \(z\)-losses still train the router. Coupling persists through \(\mathbf{h}_t\). Language modeling changes the input features used for future routing decisions, and routing selects the tokens that contribute to each repeated layer and gate gradient in Eq.~\eqref{eq:gate_grad}.

\clearpage
\section{Measuring representation shift}
\label{app:measurement}
\subsection{Sampling and aggregation}
Let \(\widehat\Delta_{\ell,j}\) denote the raw update at the positions sampled in \(\widehat X_{\ell,j}\) and \(\widehat Y_{\ell,j}\). For \(j\ge2\), Eq.~\eqref{eq:general_recursive_scaling} implies the following identity in exact arithmetic
\[
 \rms(\widehat Y_{\ell,j}-\widehat X_{\ell,j})=|\epsilon_{\ell,j}|\,\rms(\widehat\Delta_{\ell,j}).
\]
Each parallel training process (worker) samples up to 16 evenly spaced positions per layer and pass on the first microbatch of each interval. With 16 sequences this selects the first position of each. Compaction can change sampled tokens across passes and introduce padding. We pool second moments over all \(n\) positions. We measure updates directly because gates are logged at interval end.

The interval ending at step 6,380 for Recursion-specific ReZero lacks third-pass samples. We exclude it from paired update comparisons. Exit fractions use every microbatch and remain available.

We take the median across physical layers for each pass and report, then the median over reports for the early ablations. The local measurements weight sampled positions differently from the reach fractions, which cover all microbatches. The summaries in Eq.~\eqref{eq:strength} describe the scale of updates at each pass without reconstructing individual token trajectories.

\subsection{Relative updates and pooled angles}
\label{app:angles}
The relative update (Section~\ref{sec:utilization}) requires a nonzero input. The pooled angle (Section~\ref{sec:local}) also requires a nonzero output. Expanding \(\|\widehat Y_{\ell,j}-\widehat X_{\ell,j}\|_F^2\) and cancelling the common factor \(n\,d_{\rm model}\) in the cosine gives the following expressions in terms of the logged RMS values
\begin{equation}
 \begin{aligned}
 R_{\ell,j}
 &=\frac{\rms(\widehat Y_{\ell,j}-\widehat X_{\ell,j})}{\rms(\widehat X_{\ell,j})},\\[2pt]
 \theta_{\ell,j}
 &=\arccos\!\left(
 \frac{\rms(\widehat X_{\ell,j})^2+\rms(\widehat Y_{\ell,j})^2
       -\rms(\widehat Y_{\ell,j}-\widehat X_{\ell,j})^2}
 {2\,\rms(\widehat X_{\ell,j})\,\rms(\widehat Y_{\ell,j})}
 \right).
 \end{aligned}
 \label{eq:local_geometry}
\end{equation}
We compute both measures before taking medians. The pooled angle can differ from individual token angles.

Let \(s_{\ell,j}=\rms(\widehat Y_{\ell,j})/\rms(\widehat X_{\ell,j})\) denote the output-to-input RMS ratio. With \(R_{\ell,j}\) expressed as a fraction, Eq.~\eqref{eq:local_geometry} gives
\begin{equation}
 R_{\ell,j}^2=(s_{\ell,j}-1)^2+2s_{\ell,j}\bigl(1-\cos\theta_{\ell,j}\bigr).
 \label{eq:angular_change}
\end{equation}
The terms measure changes in scale and direction, respectively. For example, \(\widehat Y_{\ell,j}=2\widehat X_{\ell,j}\) gives \(R_{\ell,j}=1\) (100\%) and \(\theta_{\ell,j}=0^\circ\). At fixed input, \(\epsilon_{\ell,j}\) scales the component of \(\widehat\Delta_{\ell,j}\) perpendicular to \(\widehat X_{\ell,j}\).
\subsection{Cumulative displacement across recursions}
Consider a token that reaches pass \(j\) with nonzero states throughout. The angle between \(\mathbf{u}_{t,1}\) and \(\mathbf{u}_{t,j}\) is bounded by the sum of its intervening layer angles. Successive rotations can accumulate or cancel. Let \(\mathbf{v}_1,\ldots,\mathbf{v}_m\) be the \(m=B(j-1)\) applied layer updates after pass one. Before exit weighting, the squared displacement is
\begin{equation}
 \|\mathbf{u}_{t,j}-\mathbf{u}_{t,1}\|_2^2 =
 \sum_{a=1}^{m}\|\mathbf{v}_a\|_2^2 + 2\sum_{a<b}\langle \mathbf{v}_a,\mathbf{v}_b\rangle .
 \label{eq:drift}
\end{equation}
The angles in Table~\ref{tab:passes} describe pooled samples whose tokens can change across passes. Summing these medians would give no bound for an individual token. To test whether gating reduces cumulative drift, we would track each token from its first pass to its chosen exit and measure both displacement and angular change. The logs lack these paired states and the cross terms in Eq.~\eqref{eq:drift}.

\clearpage
\section{Detailed representation dynamics}
\label{app:profiles}
\subsection{Per-pass updates in the early-training ablations}
\label{app:early_passes}
\begin{table}[!ht]
\centering
\caption{Sampled layer updates by pass \(j\) in the 15 early ablations, before exit weighting. Each arrow connects raw RMS to applied RMS. Bold marks updates with learned gates. \(R\) is applied RMS relative to input RMS and \(\theta\) is the pooled input--output angle. We take medians across shared layers, then across the 43 reporting intervals in Figure~\ref{fig:early}.}
\label{tab:passes}
\small
\setlength{\tabcolsep}{2.5pt}
\setlength{\aboverulesep}{1.5pt}
\setlength{\belowrulesep}{1.5pt}
\renewcommand{\arraystretch}{1.00}
\begin{tabular*}{\linewidth}{@{\extracolsep{\fill}}cclccccc@{}}
\toprule
\(K\) & \(j\) & Measure & \shortstack{Token-choice\\MoR} & Uniform & Power law & \shortstack{Layer-and-recursion-\\specific ReZero} & \shortstack{Recursion-specific\\ReZero}\\
\midrule
3 & 1 & RMS & 10.16\(\,\to\,\)10.16 & 9.69\(\,\to\,\)9.69 & 8.65\(\,\to\,\)8.65 & 8.50\(\,\to\,\)8.50 & 8.41\(\,\to\,\)8.41\\
 &  & \(R\) (\%) & 21.40 & 12.73 & 12.95 & 12.94 & 15.45\\
 &  & \(\theta\) (\(^{\circ}\)) & 8.66 & 5.61 & 6.03 & 5.78 & 7.07\\
\cmidrule[0.25pt](l){2-8}
 & 2 & RMS & 4.63\(\,\to\,\)4.63 & 7.37\(\,\to\,\)3.69 & 6.70\(\,\to\,\)4.03 & 5.30\(\,\to\,\)\textbf{0.34} & 5.79\(\,\to\,\)\textbf{0.53}\\
 &  & \(R\) (\%) & 3.93 & 3.31 & 4.00 & 0.50 & 0.77\\
 &  & \(\theta\) (\(^{\circ}\)) & 1.83 & 1.51 & 1.91 & 0.27 & 0.42\\
\cmidrule[0.25pt](l){2-8}
 & 3 & RMS & 4.10\(\,\to\,\)4.10 & 7.32\(\,\to\,\)3.67 & 6.75\(\,\to\,\)2.70 & 5.66\(\,\to\,\)\textbf{0.29} & 6.06\(\,\to\,\)\textbf{0.05}\\
 &  & \(R\) (\%) & 3.17 & 2.70 & 2.25 & 0.40 & 0.08\\
 &  & \(\theta\) (\(^{\circ}\)) & 1.47 & 1.37 & 1.12 & 0.19 & 0.05\\
\midrule[0.7pt]
4 & 1 & RMS & 10.19\(\,\to\,\)10.19 & 9.43\(\,\to\,\)9.43 & 8.12\(\,\to\,\)8.12 & 7.51\(\,\to\,\)7.51 & 10.08\(\,\to\,\)10.08\\
 &  & \(R\) (\%) & 15.40 & 15.72 & 13.34 & 17.34 & 21.46\\
 &  & \(\theta\) (\(^{\circ}\)) & 6.78 & 7.48 & 6.07 & 6.88 & 10.13\\
\cmidrule[0.25pt](l){2-8}
 & 2 & RMS & 4.96\(\,\to\,\)4.96 & 5.68\(\,\to\,\)1.90 & 5.29\(\,\to\,\)2.46 & 5.37\(\,\to\,\)\textbf{0.39} & 5.47\(\,\to\,\)\textbf{0.58}\\
 &  & \(R\) (\%) & 4.71 & 2.21 & 3.18 & 0.72 & 0.79\\
 &  & \(\theta\) (\(^{\circ}\)) & 2.19 & 0.93 & 1.32 & 0.37 & 0.37\\
\cmidrule[0.25pt](l){2-8}
 & 3 & RMS & 4.52\(\,\to\,\)4.52 & 6.14\(\,\to\,\)2.05 & 5.23\(\,\to\,\)1.62 & 5.40\(\,\to\,\)\textbf{0.28} & 5.30\(\,\to\,\)\textbf{0.27}\\
 &  & \(R\) (\%) & 3.67 & 2.12 & 1.88 & 0.40 & 0.42\\
 &  & \(\theta\) (\(^{\circ}\)) & 1.69 & 0.96 & 0.88 & 0.22 & 0.20\\
\cmidrule[0.25pt](l){2-8}
 & 4 & RMS & 4.06\(\,\to\,\)4.06 & 6.66\(\,\to\,\)2.23 & 5.60\(\,\to\,\)1.30 & 5.38\(\,\to\,\)\textbf{0.22} & 5.43\(\,\to\,\)\textbf{0.08}\\
 &  & \(R\) (\%) & 2.83 & 2.17 & 1.41 & 0.40 & 0.13\\
 &  & \(\theta\) (\(^{\circ}\)) & 1.39 & 1.05 & 0.72 & 0.22 & 0.08\\
\midrule[0.7pt]
6 & 1 & RMS & 32.54\(\,\to\,\)32.54 & 12.24\(\,\to\,\)12.24 & 14.12\(\,\to\,\)14.12 & 8.02\(\,\to\,\)8.02 & 8.89\(\,\to\,\)8.89\\
 &  & \(R\) (\%) & 36.20 & 23.08 & 36.05 & 12.81 & 29.64\\
 &  & \(\theta\) (\(^{\circ}\)) & 15.34 & 9.32 & 15.26 & 5.65 & 12.24\\
\cmidrule[0.25pt](l){2-8}
 & 2 & RMS & 8.97\(\,\to\,\)8.97 & 6.36\(\,\to\,\)1.28 & 6.27\(\,\to\,\)2.17 & 5.98\(\,\to\,\)\textbf{0.95} & 4.88\(\,\to\,\)\textbf{0.59}\\
 &  & \(R\) (\%) & 5.88 & 2.33 & 3.54 & 2.21 & 1.31\\
 &  & \(\theta\) (\(^{\circ}\)) & 2.97 & 0.93 & 1.39 & 1.03 & 0.55\\
\cmidrule[0.25pt](l){2-8}
 & 3 & RMS & 8.23\(\,\to\,\)8.23 & 6.27\(\,\to\,\)1.26 & 5.96\(\,\to\,\)1.37 & 5.79\(\,\to\,\)\textbf{0.63} & 4.86\(\,\to\,\)\textbf{0.33}\\
 &  & \(R\) (\%) & 4.91 & 2.09 & 2.06 & 1.10 & 0.57\\
 &  & \(\theta\) (\(^{\circ}\)) & 2.56 & 0.84 & 0.83 & 0.47 & 0.25\\
\cmidrule[0.25pt](l){2-8}
 & 4 & RMS & 8.25\(\,\to\,\)8.25 & 6.04\(\,\to\,\)1.21 & 6.07\(\,\to\,\)1.05 & 5.82\(\,\to\,\)\textbf{0.16} & 4.84\(\,\to\,\)\textbf{0.02}\\
 &  & \(R\) (\%) & 4.28 & 1.94 & 1.62 & 0.34 & 0.04\\
 &  & \(\theta\) (\(^{\circ}\)) & 2.29 & 0.79 & 0.71 & 0.17 & 0.02\\
\cmidrule[0.25pt](l){2-8}
 & 5 & RMS & 7.36\(\,\to\,\)7.36 & 5.72\(\,\to\,\)1.15 & 6.26\(\,\to\,\)0.86 & 5.80\(\,\to\,\)\textbf{0.16} & 4.90\(\,\to\,\)\textbf{0.05}\\
 &  & \(R\) (\%) & 3.20 & 1.81 & 1.24 & 0.31 & 0.13\\
 &  & \(\theta\) (\(^{\circ}\)) & 1.70 & 0.77 & 0.54 & 0.17 & 0.07\\
\cmidrule[0.25pt](l){2-8}
 & 6 & RMS & 7.53\(\,\to\,\)7.53 & 6.46\(\,\to\,\)1.30 & 6.28\(\,\to\,\)0.72 & 5.58\(\,\to\,\)\textbf{0.17} & 5.15\(\,\to\,\)\textbf{0.32}\\
 &  & \(R\) (\%) & 3.26 & 1.94 & 1.12 & 0.47 & 0.75\\
 &  & \(\theta\) (\(^{\circ}\)) & 1.66 & 0.95 & 0.51 & 0.25 & 0.37\\
\bottomrule
\end{tabular*}
\end{table}

\clearpage
\subsection{Full-budget updates and layer profiles}
\label{app:full_profiles}
Table~\ref{tab:passes} compares methods at the same early training budget. To examine how the gates behave later in training, we follow the two \(K=3\) ReZero runs through step 14,161. Table~\ref{tab:updates} shows the final measurements for every pass, including the ungated first pass.

\begin{table}[!ht]
\centering
\caption{Full-budget runs at \(K=3\), step 14,161. We report medians across ten shared layers for each pass. Raw and applied RMS use the definitions in Table~\ref{tab:passes}. Relative update and input--output angle use Eq.~\eqref{eq:local_geometry}.}
\label{tab:updates}
\small
\begin{tabular*}{\linewidth}{@{\extracolsep{\fill}}lrrrrr@{}}
\toprule
Method & Pass & Raw & Applied & Relative (\%) & Angle (\(^{\circ}\))\\
\midrule
Layer-and-recursion-specific ReZero & 1 & 26.76 & 26.76 & 15.13 & 2.93\\
 & 2 & 14.06 & 6.60 & 2.72 & 0.92\\
 & 3 & 14.36 & 1.81 & 0.72 & 0.34\\
\midrule
Recursion-specific ReZero & 1 & 17.89 & 17.89 & 15.84 & 3.95\\
 & 2 & 10.00 & 5.46 & 2.73 & 1.23\\
 & 3 & 15.55 & 2.87 & 1.67 & 0.82\\
\bottomrule
\end{tabular*}
\end{table}

From pass two to pass three, the median proposal changes little for Layer-and-recursion-specific ReZero (14.06 to 14.36), while the applied RMS falls by 73\% (6.60 to 1.81). For Recursion-specific ReZero, the proposal increases from 10.00 to 15.55 while the applied RMS falls from 5.46 to 2.87. Relative update magnitude and input--output angle also decrease in both models.

After step 512, median applied RMS is smaller on pass three than on pass two in all 1,374 complete reports for Layer-and-recursion-specific ReZero and all 1,373 for Recursion-specific ReZero. The median proposal is smaller in 234 and 92 reports, respectively. Appendix~\ref{app:measurement} describes the missing observation.

\begin{figure}[!ht]
\centering
\includegraphics[width=.94\linewidth]{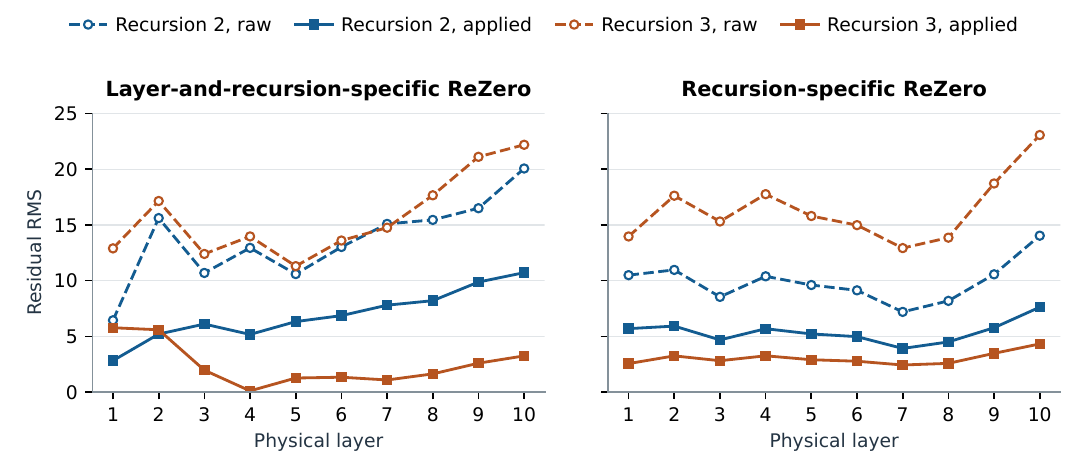}
\caption{Sampled residual magnitudes in the interval ending at step 14,161. Dashed lines show the raw proposal \(\Delta_{\ell,j}\). Solid lines show the measured displacement \(Y_{\ell,j}-X_{\ell,j}\). Both panels use the same scale. For the signs of the learned gates, see Figure~\ref{fig:diagnostics}. Appendix~\ref{app:measurement} describes sampling and padding.}
\label{fig:profiles}
\end{figure}

Layer-and-recursion-specific ReZero learns a larger gate on pass two than on pass three in layers 3--10. In the first two layers, negative gates reverse both proposals (Figure~\ref{fig:diagnostics}). Even with a shared gate, update magnitudes vary across layers. In the final \(K=3\) sample, the applied RMS at the third recursion step in Recursion-specific ReZero ranges from 2.44 to 4.33 (Figure~\ref{fig:profiles}). Layer-and-recursion-specific ReZero nearly suppresses this recursion step in layer four, where the raw RMS is 13.97 and the applied RMS is 0.12.

\clearpage
\subsection{Signed coefficients at greater depth}
At \(K=6\), all five physical layers learn negative coefficients on the last pass. The shared model makes the same sign choice with one scalar. The sign describes the direction relative to each layer's proposal.
\begin{figure}[!ht]
\centering
\includegraphics[width=.71\linewidth]{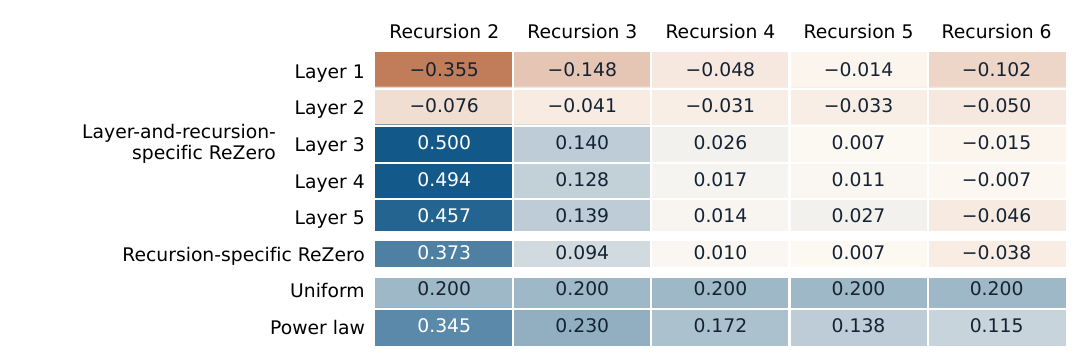}
\caption{Coefficients at \(K=6\), step 512. The first five rows show Layer-and-recursion-specific ReZero. The shared coefficients on passes two through six are \(0.373,\ 0.094,\ 0.010,\ 0.007,\ -0.038\). All learned sixth-pass gates are negative. This reverses the local proposal, which need not undo a previous update.}
\label{fig:deep}
\end{figure}

\subsection{Emergence of learned recursive refinement}
\label{sec:learned_gates}
At \(K=6\), the fraction of tokens reaching a pass can only decrease or stay constant. The strength of an update need not follow that pattern. Recursion-specific ReZero applies a median RMS of 0.59 on pass two, 0.33 on pass three and 0.02 on pass four. It then increases to 0.05 and 0.32 on passes five and six, even though raw RMS remains between 4.84 and 5.15 throughout (Table~\ref{tab:passes}).

The last increase appears in all 43 reports for Recursion-specific ReZero, in 21 for Layer-and-recursion-specific ReZero and in none for power-law scaling. The shared sixth-pass gate is negative at all 43 report ends, reaching \(-0.038\) at step 512 (Figure~\ref{fig:deep}). A negative coefficient reverses the current proposal. Whether this corrects an earlier prediction depends on the direction of earlier updates and the final readout.

\begin{figure}[!ht]
\centering
\includegraphics[width=.92\linewidth]{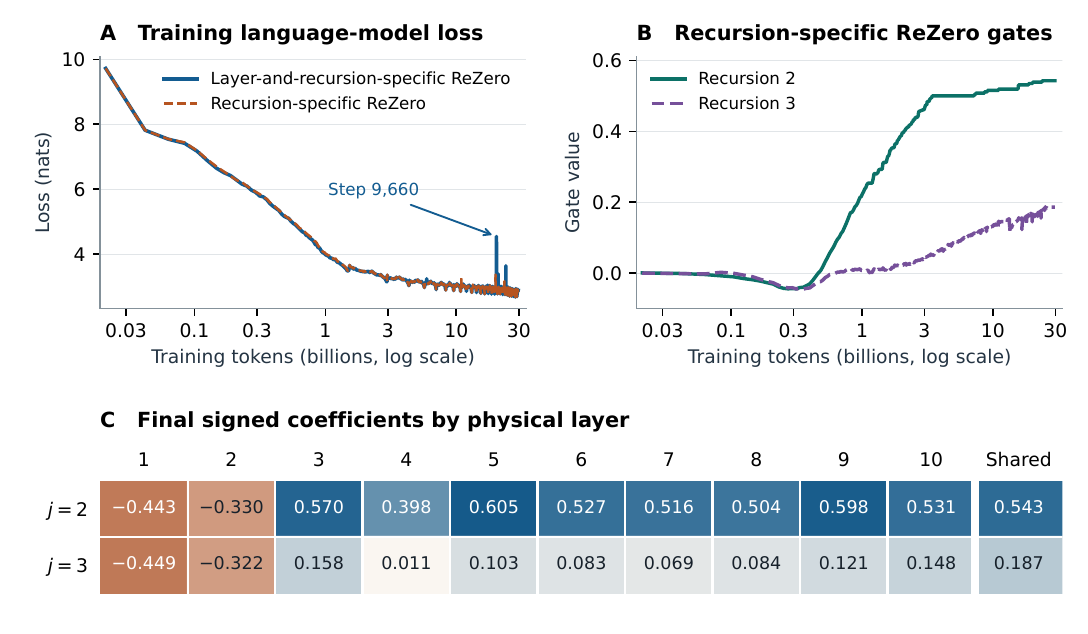}
\caption{Full \(K=3\) runs. A and B show training loss and shared gates on a logarithmic token axis. C compares final layer-specific gates with shared gates. Orange indicates negative values.}
\label{fig:diagnostics}
\end{figure}
\clearpage

At \(K=3\), the second and third shared gates reach 0.543 and 0.187 after 29.70 billion tokens (Figure~\ref{fig:diagnostics}). The median raw proposal grows by 56\% from pass two to pass three, while the median applied update shrinks by 47\%. For both gate parameterizations, the third pass applies a smaller median update than the second in every complete report after step 512 (Appendix~\ref{app:full_profiles}). The distinction persists even when the shared layers propose a larger change on the third pass.

The gates in Figure~\ref{fig:diagnostics} also show what sharing across layers gives up. The layer-specific model assigns negative gates to the first two layers on both extra passes, whereas the shared model uses a positive coefficient throughout each pass. The shared model can still vary the direction and magnitude of its applied updates through the layer proposals (Figure~\ref{fig:profiles}).

\section{Supplementary optimization diagnostics}
\label{app:dynamics}
\label{app:gradients}
\subsection{Early gradient fluctuations}
Within each run we average tied ranks. For \(\rho_\delta\), we rank \(\exp(\delta_\tau)=\max(G_\tau,G_{\tau-1})/\min(G_\tau,G_{\tau-1})\) to preserve ties. The 43 reports give 43 pairs \((I_\tau,G_\tau)\) and 42 pairs \((I_\tau,\delta_\tau)\). The first 42 intervals each cover ten steps and the last covers two.

\begin{table}[!ht]
\centering
\caption{Exit imbalance and gradients over the early intervals in Section~\ref{sec:grad}. \(I\) and \(G\) are medians and \(G_{95}\) is the empirical 95th percentile of the global gradient norm. The within-run Spearman correlations \(\rho_G\) and \(\rho_\delta\) relate exit imbalance \(I_\tau\) to the gradient norm \(G_\tau\) and its absolute log change \(\delta_\tau\), respectively.}
\label{tab:gradients}
\small
\setlength{\tabcolsep}{3pt}
\renewcommand{\arraystretch}{1.10}
\begin{tabular*}{\linewidth}{@{\extracolsep{\fill}}rlrrrrr@{}}
\toprule
\(K\) & Method & \(I\) & \(G\) & \(G_{95}\) & \(\rho_G\) & \(\rho_\delta\)\\
\midrule
3 & Token-choice MoR & \(6.98{\times}10^{-2}\) & 0.303 & 0.500 & \(-0.589\) & \(-0.005\)\\
 & Uniform & \(6.85{\times}10^{-6}\) & 0.320 & 0.473 & \(+0.448\) & \(+0.026\)\\
 & Power law & \(6.78{\times}10^{-6}\) & 0.334 & 0.495 & \(+0.020\) & \(-0.169\)\\
 & Layer-and-recursion-specific ReZero & \(4.25{\times}10^{-6}\) & 0.307 & 0.582 & \(+0.108\) & \(+0.276\)\\
 & Recursion-specific ReZero & \(5.03{\times}10^{-6}\) & 0.311 & 0.524 & \(+0.261\) & \(-0.166\)\\
\midrule
4 & Token-choice MoR & \(1.54{\times}10^{-1}\) & 0.312 & 0.502 & \(-0.704\) & \(-0.209\)\\
 & Uniform & \(9.68{\times}10^{-6}\) & 0.334 & 0.623 & \(+0.297\) & \(+0.135\)\\
 & Power law & \(1.19{\times}10^{-5}\) & 0.344 & 0.579 & \(+0.505\) & \(+0.022\)\\
 & Layer-and-recursion-specific ReZero & \(7.96{\times}10^{-6}\) & 0.316 & 0.627 & \(+0.347\) & \(+0.145\)\\
 & Recursion-specific ReZero & \(8.04{\times}10^{-6}\) & 0.344 & 0.536 & \(+0.362\) & \(+0.097\)\\
\midrule
6 & Token-choice MoR & \(1.13{\times}10^{-1}\) & 0.338 & 0.665 & \(-0.567\) & \(-0.219\)\\
 & Uniform & \(1.06{\times}10^{-5}\) & 0.348 & 0.619 & \(+0.499\) & \(+0.104\)\\
 & Power law & \(1.36{\times}10^{-5}\) & 0.336 & 0.566 & \(+0.309\) & \(+0.355\)\\
 & Layer-and-recursion-specific ReZero & \(1.59{\times}10^{-5}\) & 0.334 & 0.464 & \(+0.443\) & \(-0.002\)\\
 & Recursion-specific ReZero & \(9.81{\times}10^{-6}\) & 0.312 & 0.746 & \(+0.397\) & \(+0.247\)\\
\bottomrule
\end{tabular*}
\end{table}

At every depth Token-choice MoR shows a negative association between \(I\) and \(G\). At \(K=6\), the ReZero runs have similarly balanced exits but 95th percentiles of 0.464 and 0.746.

\clearpage
\subsection{Large gradients in the full runs}
Among 1,374 reports per run after step 512, we compare norms above the clipping threshold of 1 with the 69 most imbalanced intervals.

For Layer-and-recursion-specific ReZero, norms above 1 occur in 3 of the 69 most imbalanced intervals and 1 of the remaining 1,305. For Recursion-specific ReZero the counts are 14 of 69 and 0 of 1,305. The top 1\% of intervals by imbalance capture 2 of 4 and 10 of 14 exceedances, respectively. Using only the 1,356 ten-step intervals per run leaves the top-5\% counts unchanged.

\subsection{The transient loss increase}
\begin{figure}[!ht]
\centering
\includegraphics[width=.94\linewidth]{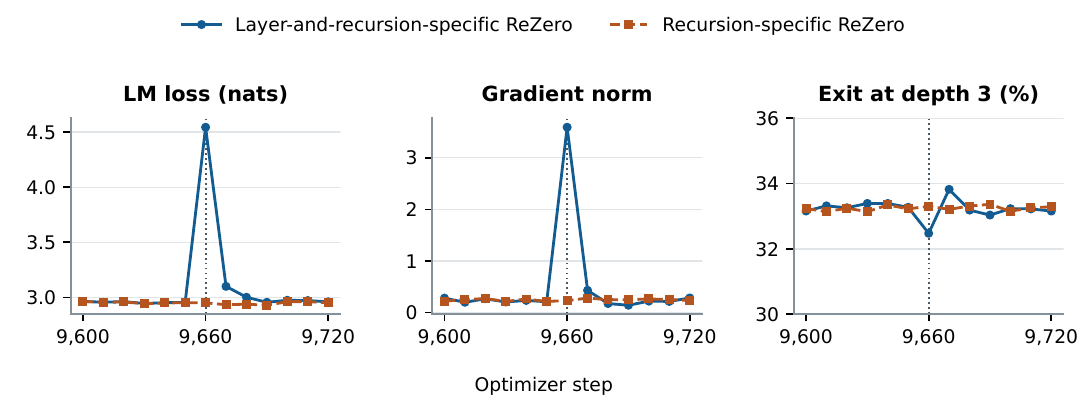}
\caption{Training near the transient loss increase in Figure~\ref{fig:diagnostics}. The dotted line marks step 9,660. Loss and exit fractions summarize ten-step intervals ending at the plotted updates. The middle panel shows the gradient norm logged at each reporting step. Both models use seed 1234.}
\label{fig:spike}
\end{figure}

Between steps 9,650 and 9,660, Layer-and-recursion-specific ReZero's training loss rises from 2.956 to 4.544 and its logged gradient norm from 0.21 to 3.59. The third-exit share falls by 0.80 percentage points (from 33.274\% to 32.477\%), and mean depth decreases from 1.999 to 1.988 passes per token. The router \(z\)-loss rises from 1.72 to 11.25 and reaches 49.50 at step 9,670, when the language-model loss has already fallen to 3.100. By step 9,690 the latter returns to 2.956. The transient loss increase coincides with a sharp rise in the global gradient norm despite a relatively small change in routing proportions, suggesting that substantial gradient fluctuations can occur even when aggregate depth utilization remains nearly unchanged.

\clearpage
\section{Computational workload and additional results}
\label{app:work}
\subsection{Forward work and padding}
We drop sequences with no active tokens and pad the rest to the longest active length. Four tokens split \(3+1\) require six positions per layer after padding. A \(2+2\) split requires four. Both counts enter the workload in Table~\ref{tab:work}.

For each forward layer execution \(i\), we record batch size \(b_i\) and padded length \(s_i\). Across workers, the total token-layers \(W\) and causal query--key pairs \(P\) are
\begin{equation}
 W=\sum_i b_i s_i,\qquad P=\sum_i b_i\,s_i(s_i+1)/2.
\end{equation}
We count two FLOPs per multiply--accumulate, using \(W\) for decoder projections, \(P\) for attention products and input-token counts for the router and vocabulary projections. We exclude elementwise operations, backpropagation and checkpoint recomputation.

\subsection{Training loss, routing and work}
We average the four training language-model losses ending at steps 490, 500, 510 and 512 or at steps 14,140, 14,150, 14,160 and 14,161. Intervals receive equal weight despite their different lengths. Exit depth uses the final interval. Work includes padding over the full trajectory. At \(K=3\), the two learned models have 117,991,700 and 117,991,682 non-embedding parameters. Both use bfloat16 with gradient checkpointing and 16 sequences per device.

\begin{table}[!ht]
\centering
\caption{Training diagnostics for seed 1234. LM is the last-four-interval training loss, distinct from held-out NLL. Exit is the final interval's mean chosen depth. Work is cumulative executed token-layers divided by cumulative input tokens. The last two rows continue the corresponding short runs.}
\label{tab:work}
\small
\begin{tabular}{@{}rrlrrr@{}}
\toprule
Steps & \(K\) & Method & LM & Exit & Work\\
\midrule
512 & 3 & Token-choice MoR & 3.9829 & 1.679 & 20.45\\
 &  & Uniform & 4.1358 & 1.995 & 22.93\\
 &  & Power law & 4.0904 & 1.984 & 23.42\\
 &  & Layer-and-recursion-specific ReZero & 3.9309 & 2.021 & 23.12\\
 &  & Recursion-specific ReZero & 3.9566 & 1.982 & 22.95\\
\midrule
512 & 4 & Token-choice MoR & 4.1414 & 1.650 & 18.65\\
 &  & Uniform & 4.0354 & 2.512 & 23.06\\
 &  & Power law & 3.9979 & 2.514 & 23.27\\
 &  & Layer-and-recursion-specific ReZero & 3.8826 & 2.475 & 23.06\\
 &  & Recursion-specific ReZero & 3.8896 & 2.502 & 23.31\\
\midrule
512 & 6 & Token-choice MoR & 4.6906 & 2.296 & 16.86\\
 &  & Uniform & 4.0079 & 3.517 & 20.71\\
 &  & Power law & 3.9599 & 3.548 & 20.61\\
 &  & Layer-and-recursion-specific ReZero & 3.8841 & 3.493 & 20.65\\
 &  & Recursion-specific ReZero & 3.8834 & 3.509 & 20.70\\
\midrule
14,161 & 3 & Layer-and-recursion-specific ReZero & 2.8762 & 2.000 & 22.78\\
 &  & Recursion-specific ReZero & 2.8691 & 2.002 & 22.66\\
\bottomrule
\end{tabular}
\end{table}

\clearpage
\renewcommand{\bibfont}{\fontsize{9.5}{11.4}\selectfont\interlinepenalty=10000}
\providecommand{\doi}[1]{\href{https://doi.org/#1}{doi: \nolinkurl{#1}}}
\setlength{\bibsep}{4pt plus 1pt minus 1pt}
\urlstyle{same}
\bibliographystyle{mor-unsrtnat}
\bibliography{references}

@inproceedings{bae2025mor,
  author        = {Bae, Sangmin and Kim, Yujin and Bayat, Reza and Kim, Sungnyun and Ha, Jiyoun and
                   Schuster, Tal and Fisch, Adam and Harutyunyan, Hrayr and Ji, Ziwei and
                   Courville, Aaron C. and Yun, Se-Young},
  title         = {{Mixture-of-Recursions: Learning Dynamic Recursive Depths for Adaptive Token-Level Computation}},
  booktitle     = {Advances in Neural Information Processing Systems},
  volume        = {38},
  pages         = {107088--107133},
  year          = {2025},
  doi           = {10.52202/085713-3229},
  url           = {https://papers.nips.cc/paper_files/paper/2025/hash/8b08bbf8b420faa6eeb4020720582ec7-Abstract-Conference.html}
}

@misc{loopmup,
  author        = {Wang, Shaowen and Li, Bingrui and Zhu, Tansheng and Zhang, Ge and Huang, Wenhao and
                   Yan, Shen and Li, Jian},
  title         = {{Loop-$\mu$P: Residual Scaling and Hyperparameter Transfer in Looped Transformers}},
  year          = {2026},
  howpublished  = {arXiv:2606.18524},
  eprint        = {2606.18524},
  archivePrefix = {arXiv},
  primaryClass  = {cs.LG},
  url           = {https://arxiv.org/abs/2606.18524v3}
}

@misc{zhouretention,
  author        = {Zhou, Peilong and Zhang, Hongtao and Huang, Yulong and Li, Cangyuan and
                   Chen, Mingyu and Wang, Ying},
  title         = {{Learning to Compute Is Not Learning to Retain or Reuse in Looped Transformers}},
  year          = {2026},
  howpublished  = {arXiv:2610.19768},
  eprint        = {2610.19768},
  archivePrefix = {arXiv},
  primaryClass  = {cs.LG},
  url           = {https://arxiv.org/abs/2610.19768}
}

@misc{rld,
  author        = {Liu, Jizhihui and Guo, Mingyue and Wang, Jinpeng and Wang, Lu and Wang, Yaowei},
  title         = {{Rectifying Latent Dynamics inside Looped Transformers}},
  year          = {2026},
  howpublished  = {arXiv:2611.37814},
  eprint        = {2611.37814},
  archivePrefix = {arXiv},
  primaryClass  = {cs.CL},
  url           = {https://arxiv.org/abs/2611.37814}
}

@misc{wangbalance,
  author        = {Wang, Lean and Gao, Huazuo and Zhao, Chenggang and Sun, Xu and Dai, Damai},
  title         = {{Auxiliary-Loss-Free Load Balancing Strategy for Mixture-of-Experts}},
  year          = {2024},
  howpublished  = {arXiv:2408.15664},
  eprint        = {2408.15664},
  archivePrefix = {arXiv},
  primaryClass  = {cs.LG},
  url           = {https://arxiv.org/abs/2408.15664}
}

@inproceedings{rezero,
  author        = {Bachlechner, Thomas and Majumder, Bodhisattwa Prasad and Mao, Henry and
                   Cottrell, Gary and McAuley, Julian},
  title         = {{ReZero is all you need: fast convergence at large depth}},
  booktitle     = {Proceedings of the Thirty-Seventh Conference on Uncertainty in Artificial Intelligence},
  editor        = {de Campos, Cassio and Maathuis, Marloes H.},
  series        = {Proceedings of Machine Learning Research},
  volume        = {161},
  pages         = {1352--1361},
  month         = {27--30 Jul},
  year          = {2021},
  publisher     = {PMLR},
  url           = {https://proceedings.mlr.press/v161/bachlechner21a.html}
}

@inproceedings{lnscaling,
  author        = {Sun, Wenfang and Song, Xinyuan and Li, Pengxiang and Yin, Lu and Zheng, Yefeng and
                   Liu, Shiwei},
  title         = {{The Curse of Depth in Large Language Models}},
  booktitle     = {Advances in Neural Information Processing Systems},
  volume        = {38},
  pages         = {181014--181046},
  year          = {2025},
  doi           = {10.52202/085713-5446},
  url           = {https://proceedings.neurips.cc/paper_files/paper/2025/hash/eeb57fdf745eb31a3c7ef22c59a4661d-Abstract-Conference.html}
}

@inproceedings{universal,
  author        = {Dehghani, Mostafa and Gouws, Stephan and Vinyals, Oriol and Uszkoreit, Jakob and
                   Kaiser, {\L}ukasz},
  title         = {{Universal Transformers}},
  booktitle     = {International Conference on Learning Representations (ICLR)},
  year          = {2019},
  url           = {https://openreview.net/forum?id=HyzdRiR9Y7}
}

@inproceedings{relaxed,
  author        = {Bae, Sangmin and Fisch, Adam and Harutyunyan, Hrayr and Ji, Ziwei and
                   Kim, Seungyeon and Schuster, Tal},
  title         = {{Relaxed Recursive Transformers: Effective Parameter Sharing with Layer-wise LoRA}},
  booktitle     = {International Conference on Learning Representations (ICLR)},
  year          = {2025},
  url           = {https://proceedings.iclr.cc/paper_files/paper/2025/hash/54d6a55225cebbdc16fbb0e45c5bdf2b-Abstract-Conference.html}
}

@inproceedings{loopformer,
  author        = {Jeddi, Ahmadreza and Ciccone, Marco and Taati, Babak},
  title         = {{LoopFormer: Elastic-Depth Looped Transformers for Latent Reasoning via Shortcut Modulation}},
  booktitle     = {International Conference on Learning Representations (ICLR)},
  year          = {2026},
  url           = {https://openreview.net/forum?id=RzYXb5YWBs}
}

@misc{arloop,
  author        = {Yao, Yuekun and Du, Yupei and Zhu, Dawei and Sun, Huan},
  title         = {{ARLoop: Fully-Open Pre-trained Looped Transformers with Attention Residuals}},
  year          = {2026},
  howpublished  = {arXiv:2611.05234},
  eprint        = {2611.05234},
  archivePrefix = {arXiv},
  primaryClass  = {cs.CL},
  url           = {https://arxiv.org/abs/2611.05234}
}

@misc{mod,
  author        = {Raposo, David and Ritter, Sam and Richards, Blake and Lillicrap, Timothy and
                   Humphreys, Peter Conway and Santoro, Adam},
  title         = {{Mixture-of-Depths: Dynamically allocating compute in transformer-based language models}},
  year          = {2024},
  howpublished  = {arXiv:2404.02258},
  eprint        = {2404.02258},
  archivePrefix = {arXiv},
  primaryClass  = {cs.LG},
  url           = {https://arxiv.org/abs/2404.02258}
}

@misc{deeploop,
  author        = {Li, Shuzhen and Zhang, Yifan and Guo, Jiacheng and Gu, Quanquan and
                   Wang, Mengdi},
  title         = {{DeepLoop: Depth Scaling for Looped Transformers}},
  year          = {2026},
  howpublished  = {arXiv:2607.13491},
  eprint        = {2607.13491},
  archivePrefix = {arXiv},
  primaryClass  = {cs.LG},
  url           = {https://arxiv.org/abs/2607.13491}
}

@misc{fullylooped,
  author        = {Fu, Rao and Yang, Zixuan and Zhang, Jiankun and Ma, Jing and Chen, Hechang and
                   Li, Yu and Chang, Yi},
  title         = {{Simply Stabilizing the Loop via Fully Looped Transformer}},
  year          = {2026},
  howpublished  = {arXiv:2605.18797},
  eprint        = {2605.18797},
  archivePrefix = {arXiv},
  primaryClass  = {cs.LG},
  url           = {https://arxiv.org/abs/2605.18797}
}

@inproceedings{stars,
  author        = {Yang, Xiao-Wen and Han, Ziyu and Zhang, Xi-Hua and Wei, Wen-Da and
                   Shao, Jie-Jing and Guo, Lan-Zhe and Li, Yu-Feng},
  title         = {{Stabilizing Recurrent Dynamics for Test-Time Scalable Latent Reasoning in Looped Language Models}},
  booktitle     = {Proceedings of the 43rd International Conference on Machine Learning},
  editor        = {Zhang, Tong and Dudik, Miroslav and Jaggi, Martin and Agarwal, Alekh and
                   Li, Sharon and Schuurmans, Dale and Zhu, Jerry and Berkenkamp, Felix and
                   Dong, Hanze and Bietti, Alberto},
  series        = {Proceedings of Machine Learning Research},
  volume        = {306},
  pages         = {144670--144682},
  month         = {06--11 Jul},
  year          = {2026},
  publisher     = {PMLR},
  url           = {https://proceedings.mlr.press/v306/yang26t.html}
}

@inproceedings{layerscale,
  author        = {Touvron, Hugo and Cord, Matthieu and Sablayrolles, Alexandre and
                   Synnaeve, Gabriel and J{\'e}gou, Herv{\'e}},
  title         = {{Going Deeper with Image Transformers}},
  booktitle     = {Proceedings of the IEEE/CVF International Conference on Computer Vision (ICCV)},
  pages         = {32--42},
  month         = {October},
  year          = {2021},
  publisher     = {IEEE},
  doi           = {10.1109/ICCV48922.2021.00010},
  url           = {https://openaccess.thecvf.com/content/ICCV2021/html/Touvron_Going_Deeper_With_Image_Transformers_ICCV_2021_paper.html}
}

@misc{elr,
  author        = {Ladhak, Faisal and Acharya, Shantanu and Akle Serano, Santiago and Sun, Simeng and
                   Ginsburg, Boris and Puvvada, Krishna C},
  title         = {{One Model to Loop Them All: Elastic Latent Recurrence for Language Models}},
  year          = {2026},
  howpublished  = {arXiv:2610.12582},
  eprint        = {2610.12582},
  archivePrefix = {arXiv},
  url           = {https://arxiv.org/abs/2610.12582}
}

@misc{loopcount,
  author        = {Kolokolov, Konstantin},
  title         = {{Loop-Count Schedules in Looped Transformers: An Empirical Study}},
  year          = {2026},
  howpublished  = {arXiv:2611.29704},
  eprint        = {2611.29704},
  archivePrefix = {arXiv},
  primaryClass  = {cs.LG},
  url           = {https://arxiv.org/abs/2611.29704}
}

@misc{uploop,
  author        = {Chen, Tieyuan and Liu, Huabin and Zhang, Yingtao and Li, Shijie and Pan, Tengyu and
                   Lin, Weiyao and Li, Jianguo},
  title         = {{UpLoop: Upcycling Large Language Models with Gated Loop}},
  year          = {2026},
  howpublished  = {arXiv:2610.25004},
  eprint        = {2610.25004},
  archivePrefix = {arXiv},
  primaryClass  = {cs.LG},
  url           = {https://arxiv.org/abs/2610.25004}
}

@inproceedings{fineweb,
  author        = {Penedo, Guilherme and Kydl{\'i}{\v{c}}ek, Hynek and Ben Allal, Loubna and
                   Lozhkov, Anton and Mitchell, Margaret and Raffel, Colin and von Werra, Leandro and
                   Wolf, Thomas},
  title         = {{The FineWeb Datasets: Decanting the Web for the Finest Text Data at Scale}},
  booktitle     = {Advances in Neural Information Processing Systems},
  volume        = {37},
  pages         = {30811--30849},
  year          = {2024},
  note          = {Datasets and Benchmarks Track},
  doi           = {10.52202/079017-0970},
  url           = {https://proceedings.neurips.cc/paper_files/paper/2024/hash/370df50ccfdf8bde18f8f9c2d9151bda-Abstract-Datasets_and_Benchmarks_Track.html}
}

@misc{smolcorpus,
  author        = {Ben Allal, Loubna and Lozhkov, Anton and Penedo, Guilherme and Wolf, Thomas and
                   von Werra, Leandro},
  title         = {{SmolLM-Corpus}},
  month         = jul,
  year          = {2024},
  howpublished  = {Hugging Face dataset},
  url           = {https://huggingface.co/datasets/HuggingFaceTB/smollm-corpus}
}

@misc{smolconfig,
  author        = {Ben Allal, Loubna and Lozhkov, Anton and Bakouch, Elie and von Werra, Leandro and
                   Wolf, Thomas},
  title         = {{SmolLM - blazingly fast and remarkably powerful}},
  year          = {2024},
  howpublished  = {Hugging Face model card},
  note          = {SmolLM-360M model configuration, revision 1182e7e},
  url           = {https://huggingface.co/HuggingFaceTB/SmolLM-360M/blob/1182e7e4297c18a8df6952f3c42deb3b55b9224f/config.json}
}

@misc{finewebtest,
  author        = {{kimyuji}},
  title         = {{FineWeb Test}},
  year          = {n.d.},
  howpublished  = {Hugging Face dataset},
  url           = {https://huggingface.co/datasets/kimyuji/fineweb-test}
}

@inproceedings{lambada,
  author        = {Paperno, Denis and Kruszewski, Germ{\'a}n and Lazaridou, Angeliki and
                   Pham, Ngoc Quan and Bernardi, Raffaella and Pezzelle, Sandro and Baroni, Marco and
                   Boleda, Gemma and Fern{\'a}ndez, Raquel},
  title         = {{The {LAMBADA} dataset: Word prediction requiring a broad discourse context}},
  booktitle     = {Proceedings of the 54th Annual Meeting of the {A}ssociation for {C}omputational {L}inguistics (Volume 1: Long Papers)},
  editor        = {Erk, Katrin and Smith, Noah A.},
  pages         = {1525--1534},
  month         = aug,
  year          = {2016},
  address       = {Berlin, Germany},
  publisher     = {Association for Computational Linguistics},
  doi           = {10.18653/v1/P16-1144},
  url           = {https://aclanthology.org/P16-1144/}
}

@inproceedings{hellaswag,
  author        = {Zellers, Rowan and Holtzman, Ari and Bisk, Yonatan and Farhadi, Ali and
                   Choi, Yejin},
  title         = {{{H}ella{S}wag: Can a Machine Really Finish Your Sentence?}},
  booktitle     = {Proceedings of the 57th Annual Meeting of the {A}ssociation for {C}omputational {L}inguistics},
  editor        = {Korhonen, Anna and Traum, David and M{\`a}rquez, Llu{\'i}s},
  pages         = {4791--4800},
  month         = jul,
  year          = {2019},
  address       = {Florence, Italy},
  publisher     = {Association for Computational Linguistics},
  doi           = {10.18653/v1/P19-1472},
  url           = {https://aclanthology.org/P19-1472/}
}

@article{piqa,
  author        = {Bisk, Yonatan and Zellers, Rowan and Le Bras, Ronan and Gao, Jianfeng and
                   Choi, Yejin},
  title         = {{PIQA: Reasoning about Physical Commonsense in Natural Language}},
  journal       = {Proceedings of the AAAI Conference on Artificial Intelligence},
  volume        = {34},
  number        = {05},
  pages         = {7432--7439},
  month         = apr,
  year          = {2020},
  doi           = {10.1609/aaai.v34i05.6239},
  url           = {https://ojs.aaai.org/index.php/AAAI/article/view/6239}
}

@article{winogrande,
  author        = {Sakaguchi, Keisuke and Le Bras, Ronan and Bhagavatula, Chandra and Choi, Yejin},
  title         = {{WinoGrande: An Adversarial Winograd Schema Challenge at Scale}},
  journal       = {Proceedings of the AAAI Conference on Artificial Intelligence},
  volume        = {34},
  number        = {05},
  pages         = {8732--8740},
  month         = apr,
  year          = {2020},
  doi           = {10.1609/aaai.v34i05.6399},
  url           = {https://ojs.aaai.org/index.php/AAAI/article/view/6399}
}

@misc{arc,
  author        = {Clark, Peter and Cowhey, Isaac and Etzioni, Oren and Khot, Tushar and
                   Sabharwal, Ashish and Schoenick, Carissa and Tafjord, Oyvind},
  title         = {{Think you have Solved Question Answering? Try ARC, the AI2 Reasoning Challenge}},
  year          = {2018},
  howpublished  = {arXiv:1803.05457},
  eprint        = {1803.05457},
  archivePrefix = {arXiv},
  primaryClass  = {cs.AI},
  url           = {https://arxiv.org/abs/1803.05457}
}

@inproceedings{mmlu,
  author        = {Hendrycks, Dan and Burns, Collin and Basart, Steven and Zou, Andy and
                   Mazeika, Mantas and Song, Dawn and Steinhardt, Jacob},
  title         = {{Measuring Massive Multitask Language Understanding}},
  booktitle     = {International Conference on Learning Representations (ICLR)},
  year          = {2021},
  url           = {https://openreview.net/forum?id=d7KBjmI3GmQ}
}

@misc{adaponderlm,
  author        = {Song, Shixiang and Li, He and Wang, Zitong and Zeng, Boyi and Song, Feichen and
                   Wang, Yixuan and Xu, Zhiqin John and He, Ziwei and Lin, Zhouhan},
  title         = {{AdaPonderLM: Gated Pondering Language Models with Token-Wise Adaptive Depth}},
  year          = {2026},
  howpublished  = {arXiv:2603.01914},
  eprint        = {2603.01914},
  archivePrefix = {arXiv},
  primaryClass  = {cs.CL},
  url           = {https://arxiv.org/abs/2603.01914}
}
\end{document}